\documentclass[10pt,twocolumn,letterpaper]{article}

\usepackage{cvpr}              
\usepackage{cuted}
\usepackage{caption}
\usepackage{adjustbox}
\usepackage{capt-of}
\usepackage{multirow}
\usepackage{amssymb}
\usepackage{url}
\usepackage{graphicx}
\usepackage{amsmath,amssymb,amsfonts}
\usepackage{bm}
\usepackage{algorithm}
\usepackage{algpseudocode}
\usepackage{booktabs}
\usepackage{xcolor}
\usepackage{colortbl}
\usepackage{wrapfig}
\usepackage{makecell}
\definecolor{cvprblue}{rgb}{0.21,0.49,0.74}
\usepackage[pagebackref,breaklinks,colorlinks,allcolors=cvprblue]{hyperref}

\def\confName{CVPR}
\def\confYear{2027}

\title{Rethinking 4D Occupancy Forecasting as Structured Scene Evolution}

\author{
Guangfa Wang$^{1}$ \quad
Zhiqiang Yan$^{2}$ \quad
Wenxuan Fang$^{1}$ \quad
Yuan Wu$^{1}$ \quad
Jun Li$^{1*}$ \\[2pt]
$^{1}$Nanjing University of Science and Technology \qquad
$^{2}$National University of Singapore
}

\begin{document}
\maketitle

\begin{strip}
    \centering
    \includegraphics[width=0.93\textwidth]{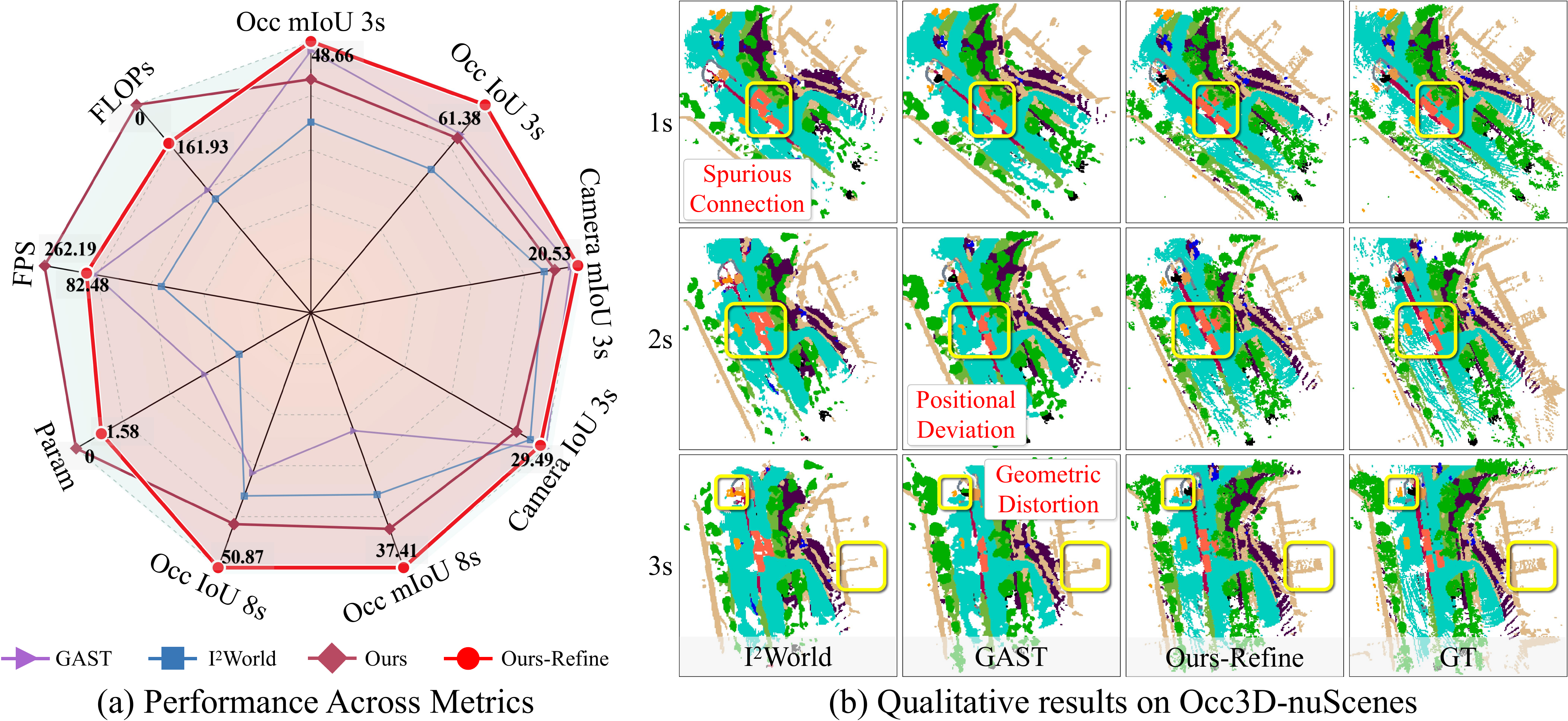}
    \captionof{figure}{
        \textbf{Overall comparison on Occ3D-nuScenes.}
        (a) Quantitative results on forecasting accuracy, efficiency,
        and model complexity at short- and long-term horizons.
        (b) Qualitative results at 1s/2s/3s, with highlights marking
        typical failures of existing methods. Ours-Refine reduces
        spurious inter-instance connections and positional deviations
        while preserving fine-grained geometry.
    }
    \label{fig:performance}
\end{strip}

\begin{abstract}
    We introduce \textbf{MotionWorld}, a simple yet effective training-free analytical occupancy world model that decomposes 4D forecasting into static-scene propagation and instance-level motion extrapolation. For static background, we leverage ego-motion priors to warp historical background and present \textit{Boundary-aware Conservative Completion} (BCC) to conservatively fill warping-induced holes. For dynamic objects, we propose \textit{Trajectory Instance Association} (TIA) to recover a sparse trajectory per instance, and \textit{Self-Validated Motion Extrapolation} (SVME) to select among stationary, constant-velocity, constant-acceleration, exponentially smoothed motion and turning hypotheses via historical replay. The extrapolated instances are then fused with the propagated background to produce future occupancy. We further present \textbf{MotionWorld-Refine}, a compact variant that learns targeted corrections using the analytical forecast as a structured prior, improving accuracy while mitigating the structural distortions of unconstrained full-scene generation. On Occ3D-nuScenes, MotionWorld attains highly \textit{\textbf{competitive accuracy}} at \textbf{265.19} FPS on a dual-core CPU, achieving a \textbf{3.5$\times$} speedup over the previous fastest approach running on an RTX 4090 GPU. 
Under the GT occupancy setting, MotionWorld-Refine establishes a new state of the art, surpassing the previous best method by \textbf{1.26\%} semantic mIoU and \textbf{5.14\%} geometric IoU with only \textbf{13\%} of its parameters.
Over an 8-second horizon, it maintains the average gains of \textbf{13.29\%} and \textbf{11.81\%} in semantic mIoU and geometric IoU, respectively. 
\end{abstract}

\begin{figure*}[t]
    \centering
    \includegraphics[width=0.95\linewidth]{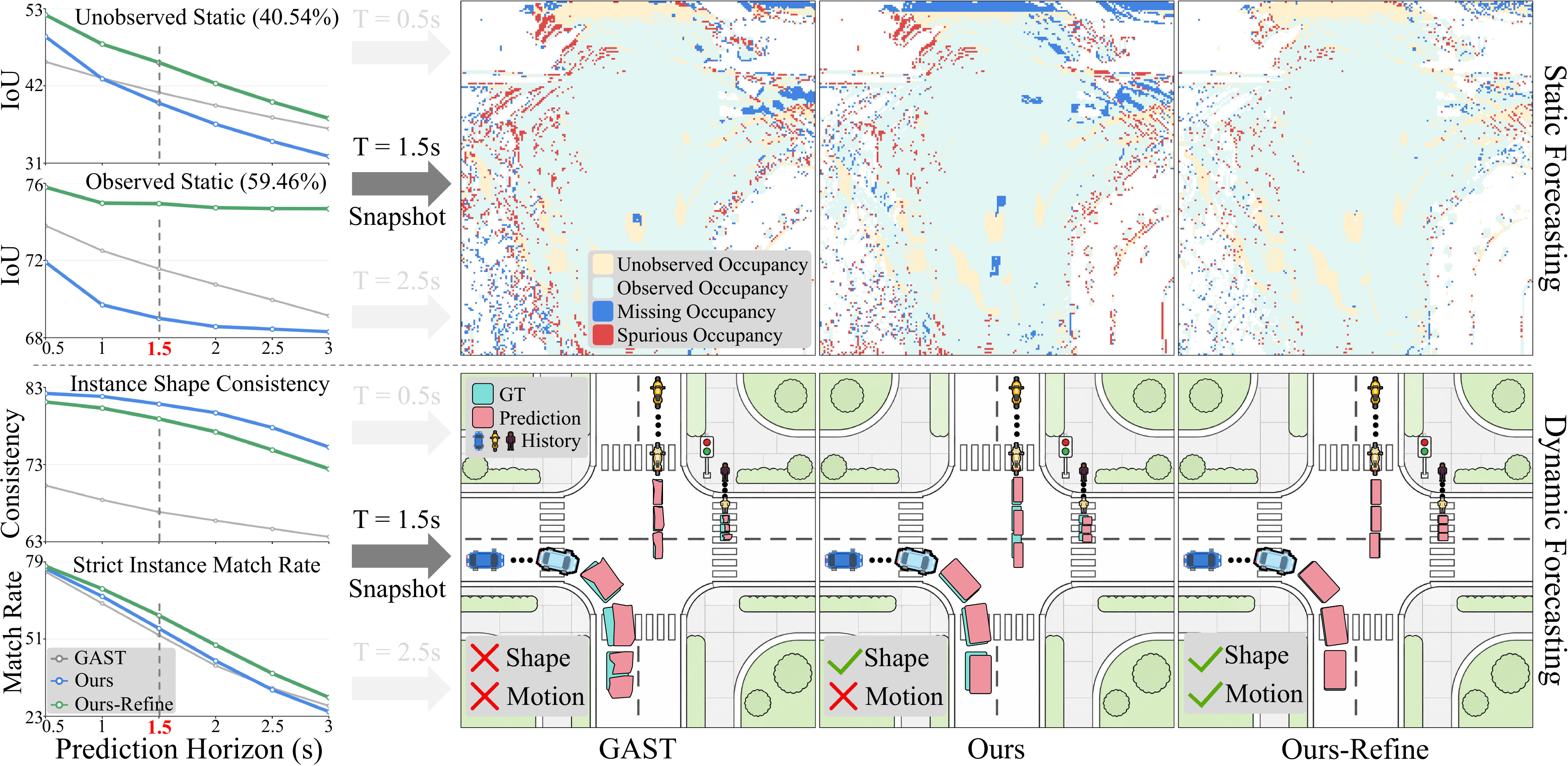}
\caption{
\textbf{Static and dynamic forecasting analysis.}
\textbf{Top:} Future static occupancy splits into historically observed ($59.46\%$) and unobserved ($40.54\%$) regions. The consistently lower IoU in unobserved regions highlights the difficulty of static completion; the $T{=}1.5$\,s snapshot visualizes missing and spurious occupancy across methods.
\textbf{Bottom:} Instance shape consistency and strict match rate degrade with the forecasting horizon. Our training-free core preserves geometry via rigid propagation but is limited by analytical motion extrapolation, whereas Ours-Refine improves motion accuracy while largely retaining shape consistency.}
    \label{fig:motivation}
\end{figure*}
\section{Introduction}
4D occupancy world models forecast the voxel-wise geometric and semantic
evolution of driving scenes from historical 3D occupancy observations~\citep{ICLR2026_S2GO,ICCV2025_ALOcc,ECCV24_SparseOcc}. 
Accurate and temporally consistent forecasts of future occupancy are essential for motion planning~\citep{ECCV2024_Occworld,AAAI2025_Occworld,ArXiv2024_DFITOccworld}, out-of-distribution scene generation~\citep{CVPR2025_Uniscene,CVPR2026_GenieDrive},
and closed-loop simulation and evaluation~\citep{CVPR2025_DrivingSphere,ArXiv2026_OccSim}.
More fundamentally, by jointly reasoning about the geometric and semantic evolution of dynamic 3D environments, 
4D occupancy forecasting constitutes a core problem in predictive scene understanding.

Existing occupancy world models generally adopt autoregressive token prediction~\citep{ECCV2024_Occworld,ArXiv2024_Occllama,Arxiv2025_DeltaTriplane,ICLR2025_Preworld}
diffusion-based synthesis~\citep{ArXiv2024_DOME,CVPR2025_Uniscene,NeurIPS2026_COME}, or end-to-end spatio-temporal 
modeling~\citep{ICCV2025_I2World,ArXiv2026_GAST,CVPR2026_GenieDrive} to forecast future scenes.
However, despite their different architectures, these methods typically forecast the entire scene jointly, without explicitly modeling the distinct evolution mechanisms of static regions and dynamic instances.
As shown in the static forecasting panel of Fig.~\ref{fig:motivation}, future static occupancy comprises historically observed regions ($59.46\%$), 
which should be preserved, and previously unobserved regions ($40.54\%$), which require completion.
As shown in Fig.~\ref{fig:performance}, treating both regions through homogeneous scene generation may corrupt reliable observations while failing to recover unseen.
In the dynamic forecasting panel of Fig.~\ref{fig:motivation}, dynamic instances exhibit a different evolution pattern: their positions change over time, 
whereas their identities and physical shapes should remain consistent. However, scene-level forecasting entangles motion 
estimation with voxel synthesis, leading to accumulated trajectory errors and non-rigid shape distortions over longer horizons.

Motivated by these observations, we propose \textbf{MotionWorld}, a training-free analytical occupancy world model that 
explicitly decomposes scene evolution into static propagation and instance-level motion extrapolation. 
For static regions, MotionWorld uses known ego-motion to propagate reliable occupancy and Boundary-aware Conservative Completion (BCC) to conservatively complete
warping-induced holes.
For dynamic instances, Trajectory Instance Association (TIA) associates each current instance with class-consistent historical
observations to recover its sparse trajectory.
Self-Validated Motion Extrapolation (SVME) then evaluates a compact set of analytical motion hypotheses through historical 
replay and selects the hypothesis best supported by each instance's observed trajectory. The selected motion is extrapolated
into the future and used to rigidly propagate the complete current instance, thereby decoupling motion estimation from 
geometry synthesis and preserving instance shape. The propagated static scene and dynamic instances are finally
fused to produce future semantic occupancy.
We further introduce \textbf{MotionWorld-Refine}, an optional lightweight extension that treats the analytical forecast 
as a structured prior and learns targeted corrections for unseen static regions and residual motion errors. Our main contributions are as follows:

\begin{itemize}
    \item We introduce MotionWorld, a training-free framework that decomposes 4D occupancy forecasting into ego-motion-aware static propagation and instance motion extrapolation. BCC completes boundary gaps, while TIA and SVME recover trajectories and select instance-specific motion hypotheses through historical replay.
    
    \item We further present MotionWorld-Refine, a light- weight, structure-preserving extension that reformulates learned forecasting from full-scene generation into localized residual correction over the analytical
    forecast. This formulation improves forecasting accuracy while retaining reliable scene structure and instance geometry.

    \item Extensive experiments establish complementary advantages: MotionWorld achieves competitive accuracy at \textbf{265.19} FPS on a dual-core CPU, while MotionWorld-Refine sets a new state of the art with only \textbf{13\%} of GAST's parameters, improving mIoU and IoU by \textbf{1.26\%} and \textbf{5.14\%}. Across the
    8-second rollout, these gains reach \textbf{13.29\%} and \textbf{11.81\%} on average.
\end{itemize}

\section{Related Work}
\textbf{Occupancy world models.}
Early approaches establish a token-based autoregressive paradigm that compresses occupancy into discrete
latents~\citep{Arxiv2013_AE,NIPS17_VQVAE} and predicts future scene tokens~\citep{ECCV2024_Occworld,ArXiv2024_Occllama}.
Subsequent work improves the efficiency and temporal expressiveness of this
paradigm through structured latent representations and intra--inter scene
tokenization~\citep{Arxiv2025_DeltaTriplane,ICCV2025_I2World}. A complementary
line adopts continuous latent spaces and diffusion models to improve generation
fidelity, temporal coherence, and controllability~\citep{ArXiv2024_DOME,CVPR2025_Uniscene}.
More recent structured predictors incorporate decoupled voxel flow or
geometry-aware spatio-temporal context to better capture scene
evolution~\citep{ArXiv2024_DFITOccworld,ArXiv2026_GAST,CVPR2026_SparseWorldTC}.
Despite advances in scene representation and geometric propagation, these
methods largely rely on learned dynamics rather than explicitly selecting
motion states for individual occupancy instances.
In contrast, MotionWorld separates static background and dynamic instances
directly in semantic occupancy space, propagating the former with ego-motion
and extrapolating the latter under instance-specific motion states selected
from historical observations.

\textbf{Motion-aware forecasting.}
In occupancy space, flow-based methods propagate observed voxels using
ego-motion and learned dynamic flow~\citep{ArXiv2024_DFITOccworld}, while
related approaches jointly predict occupancy and scene flow to improve
temporal reasoning~\citep{CVPR2025_STCOcc}.
At the instance level, trajectory forecasters predict multimodal futures
from tracked agent histories and map context~\citep{CVPR2020_VectorNet,NeurIPS2022_MTR}.
Anchor-based methods further score or refine predefined trajectory
hypotheses~\citep{CoRL2020_MultiPath,CVPR2020_CoverNet}.
These methods either learn dense motion in occupancy space or rely on
pre-associated tracks and learned trajectory predictors.
In contrast, TIA recovers sparse instance histories directly from semantic
occupancy, and SVME selects an instance-specific analytical motion hypothesis
by testing how well it predicts held-out observations within that history.
The selected motion then propagates the complete instance without learning
a motion selector or synthesizing its geometry anew.

\begin{figure*}[t]
    \centering
    \includegraphics[width=0.97\linewidth]{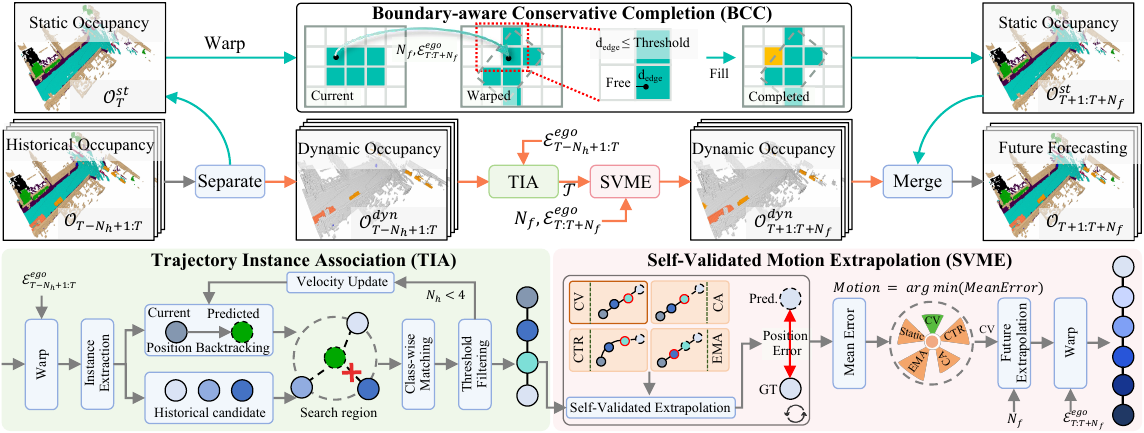}
    \caption{\textbf{MotionWorld} consists of two branches for future semantic occupancy: a dynamic branch that associates instances across ego-aligned historical occupancies via TIA, selects per-instance motion hypotheses through historical replay using SVME, and rigidly propagates each instance; and a static branch that warps the current static occupancy and fills warping-induced holes using BCC.}
    \label{fig:pipeline}
\end{figure*}

\section{Methodology}
\subsection{Overview}
We introduce \textbf{MotionWorld}, a simple yet effective training-free
analytical framework that disentangles static-scene persistence from
dynamic-instance motion for future semantic occupancy forecasting, as illustrated in
Fig.~\ref{fig:pipeline}.
Let $T$ denote the current time, $N_h$ the number of input frames, and $N_f$ the number of future prediction frames. Given an occupancy history $\mathcal{O}_{T-N_h+1:T}$, we extract dynamic-instance voxels $\mathcal{O}^{dyn}_{T-N_h+1:T}$ from each input frame and retain the remaining occupied voxels in the current frame
as the static scene $\mathcal{O}^{st}_{T}$.
In the dynamic branch, we present \textit{Trajectory Instance Association} (TIA,
\textbf{\S\ref{sec:tia}}) to construct instance representations $\mathcal{T}$ from
$\mathcal{O}^{dyn}_{T-N_h+1:T}$ using known historical ego-motion
$\mathcal{E}^{ego}_{T-N_h+1:T}$. \textit{Self-Validated Motion Extrapolation} (SVME,
\textbf{\S\ref{sec:svme}}) then selects instance-specific motion hypotheses through
historical replay and uses $N_f$ and future ego-motion $\mathcal{E}^{ego}_{T:T+N_f}$ to produce the final
dynamic forecast $\mathcal{O}_{T+1:T+N_f}^{dyn}$.
In parallel, the static branch propagates $\mathcal{O}_T^{st}$ into the next
$N_f$ ego frames using $\mathcal{E}^{ego}_{T:T+N_f}$ and applies \textit{Boundary-aware Conservative Completion} (BCC,
\textbf{\S\ref{sec:bcc}}) to fill warping-induced boundary gaps,
producing $\mathcal{O}_{T+1:T+N_f}^{st}$. The propagated
static and dynamic components are then merged voxel-wise to obtain the final
forecast $\mathcal{O}_{T+1:T+N_f}$, with dynamic labels taking
precedence in voxel conflicts. 
Furthermore, \textbf{\S\ref{sec:motionworld-refine}} introduces \textbf{MotionWorld-Refine}, a model that learns lightweight corrections to refine the merged predictions.

\subsection{Trajectory Instance Association}
\label{sec:tia}
TIA constructs representations for each current dynamic instance by associating instances across the dynamic occupancy sequence
$\mathcal{O}_{T-N_h+1:T}^{dyn}$ using known historical ego-motion $\mathcal{E}_{T-N_h+1:T}^{ego}$. Its overall process is defined by
\begin{equation}
\begin{aligned}
\mathcal{T}
&=
\{(I_i^T,\tau_i,\mathbf{v}_i)\}_{i=1}^{N_T}
\\
&=
\operatorname{TIA}\!\left(
    \mathcal{O}_{T-N_h+1:T}^{dyn},
    \mathcal{E}_{T-N_h+1:T}^{ego}
\right),
\end{aligned}
\end{equation}
where $N_T$ is the number of current dynamic
instances. For the $i$-th instance, $I_i^T$, $\tau_i$, and $\mathbf{v}_i$ denote its
complete current instance, sparse historical BEV trajectory, and estimated planar velocity, respectively. TIA first uses $\mathcal{E}_{T-N_h+1:T}^{ego}$ to warp the historical dynamic
occupancies $\mathcal{O}_{T-N_h+1:T-1}^{dyn}$ into the ego coordinate frame at time $T$, yielding the aligned sequence
$\bar{\mathcal{O}}_{T-N_h+1:T-1}^{dyn}$.

\noindent\textit{\textbf{Complete current instance $I_i^T$.}}
We obtain current instances by identifying connected components of
same-class occupied voxels in the BEV projection of
$\mathcal{O}_T^{dyn}$. Each instance $I_i^T$ is represented by its semantic class, occupied voxel set, and BEV center~\citep{TPAMI2024_Bevformer} $\boldsymbol{\mu}_{i,xy}^{T}$.
These instances form the current instance set $\mathcal{I}_T=\{I_i^T\}_{i=1}^{N_T}$. Applying the same extraction to $\bar{\mathcal{O}}_{T-N_h+1:T-1}^{dyn}$ yields the candidate sets $\{\bar{\mathcal{I}}_{T-a}^{T}\}_{a=1}^{N_h-1}$.

\noindent\textit{\textbf{Velocity-guided trajectory recovery
$(\tau_i,\mathbf{v}_i)$.}}
Using $\mathcal{I}_T$ and  $\{\bar{\mathcal{I}}_{T-a}^{T}\}_{a=1}^{N_h-1}$, we initialize
each trajectory at its current BEV center,
$\tau_i(0)=\boldsymbol{\mu}_{i,xy}^{T}$, with zero velocity
$\mathbf{v}_i=\mathbf{0}$. The historical frames are then processed from
recent to distant. Temporal offsets are measured in frames, and velocities are expressed as planar displacement per frame. At offset $a$, the current center is backtracked as
\begin{equation}
    \mathbf{q}_i^{(a)}
    =
    \boldsymbol{\mu}_{i,xy}^{T}
    -
    \mathbb{I}\!\left[\|\mathbf{v}_i\|_2>\theta_v\right]
    \sqrt{a}\,\mathbf{v}_i,
\end{equation}
where $\mathbb{I}[\cdot]$ is the indicator function and $\theta_v$
is a speed threshold that suppresses backtracking for nearly static instances. Instead
of the linear displacement $a\mathbf{v}_i$, we use
$\sqrt{a}\mathbf{v}_i$ so that the backtracking distance grows sublinearly with the temporal offset, reducing the influence of velocity errors on distant historical frames. Within each semantic class, we perform one-to-one Hungarian matching~\citep{NRLQ1955_Hungarian}
between the backtracked centers and the candidate centers in
$\bar{\mathcal{I}}_{T-a}^{T}$. Matches are then filtered by distance
and voxel-count ratio.

For an accepted match with center
$\bar{\boldsymbol{\mu}}_{j,xy}^{T-a}$, we set
$\tau_i(-a)=\bar{\boldsymbol{\mu}}_{j,xy}^{T-a}$
and compute a velocity observation from its displacement to the current center. The running
velocity is updated as
\begin{equation}
\begin{aligned}
\mathbf{v}_i
&\leftarrow
\mathbf{v}_i+\mathbf{K}_i^{(a)}
\bigl(\mathbf{z}_i^{(a)}-\mathbf{v}_i\bigr),
\\
\mathbf{z}_i^{(a)}
&=
\frac{
    \boldsymbol{\mu}_{i,xy}^{T}
    -\bar{\boldsymbol{\mu}}_{j,xy}^{T-a}
}{a}.
\end{aligned}
\end{equation}
where $\mathbf{K}_i^{(a)}$ is an age-aware Kalman gain~\citep{ControlTheory2001_Kalman}. The updated velocity
guides association in the next historical frame, jointly producing the sparse
trajectory $\tau_i$ and the final velocity estimate $\mathbf{v}_i$.

Collecting the current geometry and recovered motion of all instances gives $\mathcal{T}=\{(I_i^T,\tau_i,\mathbf{v}_i)\}_{i=1}^{N_T}$,
which is passed to SVME for future extrapolation.

\subsection{Self-Validated Motion Extrapolation}
\label{sec:svme}

Given the representations $\mathcal{T}$ from TIA, the prediction
horizon $N_f$, and future ego-motion $\mathcal{E}^{ego}_{T:T+N_f}$, SVME
selects an instance-specific motion hypothesis and uses it to forecast
dynamic occupancy:
\begin{equation}
\begin{aligned}
\mathcal{O}_{T+1:T+N_f}^{dyn}
&=
\bigcup_{i=1}^{N_T}
O_i^{T+1:T+N_f}(m_i^\star)
\\
&=
\operatorname{SVME}\!\left(
    \mathcal{T},N_f,\mathcal{E}^{ego}_{T:T+N_f}
\right).
\end{aligned}
\end{equation}
Here, $m_i^\star$ denotes the motion hypothesis selected for instance $i$,
and $O_i^{T+1:T+N_f}(m_i^\star)$ denotes its future occupancy under
$m_i^\star$, expressed in the corresponding future ego frames. Aggregating these instance predictions yields the dynamic forecast $\mathcal{O}_{T+1:T+N_f}^{dyn}$.

\textit{\textbf{Selected motion hypothesis $m_i^\star$.}}
SVME evaluates a compact motion bank
\begin{equation}
\mathcal{M}=\{\mathrm{Static},\mathrm{CV},\mathrm{CA},
\mathrm{CTR},\mathrm{EMA}\}
\end{equation}
which comprises stationary, constant-velocity, constant-acceleration,
constant-turn-rate, and exponentially smoot-hed motion hypotheses.
For a current instance $I_i^T$, we score each candidate by replaying its
observed trajectory $\tau_i$. The set of valid historical anchor--endpoint
pairs is
\begin{equation}
\mathcal{R}_i
=
\left\{
\begin{aligned}
(s,\ell)\;\bigm|\;&
s<0,\ \ell>0,\ s+\ell\leq0,
\\
&
s,s+\ell\in\operatorname{dom}(\tau_i)
\end{aligned}
\right\},
\end{equation}
where $\operatorname{dom}(\tau_i)$ contains the offsets of observed
positions relative to the current frame $T$. Offset $0$ corresponds
to $T$, and negative offsets indicate historical frames. At each anchor $s$,
candidate $m$ predicts a displacement $\boldsymbol{\Delta}_{i,m}^{(s)}(\ell)$ using only observations at or before $s$. We compare this prediction with the observed endpoint to obtain the mean replay error
\begin{equation}
E_i(m)
=
\frac{
    \displaystyle
    \sum_{(s,\ell)\in\mathcal{R}_i}
    \left\|
    \tau_i(s)
    +
    \boldsymbol{\Delta}_{i,m}^{(s)}(\ell)
    -
    \tau_i(s+\ell)
    \right\|_2
}{
    |\mathcal{R}_i|
}.
\label{eq:svme-replay}
\end{equation}
Since the endpoint is withheld when estimating the candidate's motion, the
replay directly measures its ability to predict an observed but unseen
position. For instance $i$, we select the hypothesis with the lowest valid replay error:
\begin{equation}
m_i^\star=\arg\min_{m\in\mathcal{M}}E_i(m),
\label{eq:svme-selection}
\end{equation}
If no valid pair exists, SVME falls back to the velocity estimated by TIA,
or to stationary motion when that estimate is unavailable.

\textit{\textbf{Future instance occupancy $O_i^{T+1:T+N_f}$.}}
With $m_i^\star$ selected, SVME leverages the full observed trajectory $\tau_i$ to predict the future planar displacements of instance $i$:
\begin{equation}
\boldsymbol{\Delta}_i^{1:N_f}
=
\boldsymbol{\Delta}_{i,m_i^\star}(1:N_f).
\end{equation}
Let $O_i^T$ denote the occupied voxels of its current instance $I_i^T$.
Applying the same displacement to every voxel at each future step yields
\begin{equation}
\bar O_i^{T+1:T+N_f}
=
\operatorname{FutureExtrapolate}\!\left(
O_i^T,\boldsymbol{\Delta}_i^{1:N_f}
\right).
\label{eq:svme-rigid-propagation}
\end{equation}
This rigid translation preserves the observed instance geometry, including its vertical structure. We aggregate the extrapolated instances into $\bar{\mathcal{O}}_{T+1:T+N_f}^{dyn}$ in the current ego frame, and then transform them into the corresponding future ego frames:
\begin{equation}
\mathcal{O}_{T+1:T+N_f}^{dyn}
=
\operatorname{Warp}\!\left(
\bar{\mathcal{O}}_{T+1:T+N_f}^{dyn},
\mathcal{E}^{ego}_{T:T+N_f}
\right).
\label{eq:svme-future-warp}
\end{equation}
The resulting dynamic forecast is subsequently combined with the static
forecast produced by the next BCC.

\begin{figure*}[t]
    \centering
    \includegraphics[width=0.97\linewidth]{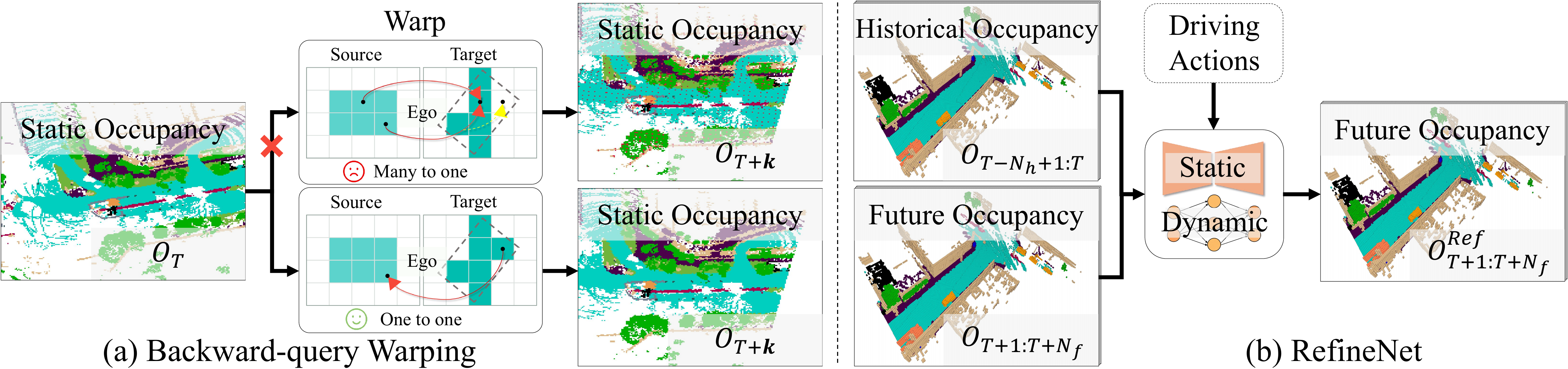}
    \vskip -0.05in
    \caption{\textbf{Static propagation and learned refinement.} (a) Backward warping with boundary-aware conservative completion. (b) \textbf{MotionWorld-Refine} corrects static occupancy and dynamic motion.}
    \label{fig:warp-and-refine}
\end{figure*}

\subsection{Boundary-Aware Conservative Completion}
\label{sec:bcc}

Given the current static occupancy $\mathcal{O}_T^{st}$ and future
ego-motion $\mathcal{E}^{ego}_{T:T+N_f}$, we first propagate the static
scene into future ego frames and then complete gaps along its transformed
boundaries:
\begin{equation}
\begin{aligned}
&\mathcal{O}_{T+1:T+N_f}^{st}
=
\operatorname{BCC}\!\Bigl(
\operatorname{Warp}\!\bigl(
    \mathcal{O}_T^{st},
    \mathcal{E}^{ego}_{T:T+N_f}
\bigr),
\ \tau_{\mathrm{edge}},\ N_f
\Bigr)
\end{aligned}
\end{equation}
where $\tau_{\mathrm{edge}}$ controls the extent of boundary completion.

\textit{\textbf{Warped static occupancy.}}
Since static structures remain fixed in the world, their apparent displacement
arises solely from changes in the ego coordinate frame. For each future step
$k\in\{1,\ldots,N_f\}$, the known ego-motion
$\mathcal{E}^{ego}_{T:T+N_f}$ determines the relative transform $\mathbf T^{ego}_{T\rightarrow T+k}$ by composing the pose changes from $T$ to $T+k$. For a target voxel centered at $\mathbf y$ in frame $T+k$, we apply the inverse transform to locate its corresponding position in the current frame:
\begin{equation}
\bar{\mathcal{O}}_{T+k}^{st}(\mathbf y)
=
\mathcal{O}_T^{st}\!\left(
    \left(\mathbf T^{ego}_{T\rightarrow T+k}\right)^{-1}
    \mathbf y
\right).
\end{equation}
Sampling the current static occupancy at these source positions avoids
the many-to-one collisions of forward scattering and yields the warped
static occupancy $\bar{\mathcal{O}}_{T+1:T+N_f}^{st}$, as illustrated in
Fig.~\ref{fig:warp-and-refine}(a).

\textit{\textbf{Completed static occupancy.}}
Voxel discretization can still leave thin free-space gaps along the warped
semantic boundaries. For a transformed occupied voxel, BCC considers the
neighboring target cell across a boundary only when its distance to that
boundary satisfies $d_{\mathrm{edge}}\leq\tau_{\mathrm{edge}}$. The source
semantic label is copied only if the neighboring cell remains free after
warping. Thus, BCC fills local boundary gaps without overwriting existing
occupancy, producing $\mathcal{O}_{T+1:T+N_f}^{st}$.

Finally, Finally, we combine the completed static occupancy with $\mathcal{O}_{T+1:T+N_f}^{dyn}$ from SVME. Where the two components overlap, dynamic labels take precedence, yielding the MotionWorld forecast $\mathcal{O}_{T+1:T+N_f}$.

\begin{table*}[t]
    \centering
    \setlength{\abovecaptionskip}{0pt}
    \caption{Occupancy forecasting on Occ3D-nuScenes with ground-truth and camera-predicted inputs, evaluated by semantic mIoU and geometric IoU at 1/2/3s and their averages (no camera-visible mask). Dark/light purple mark the best/second-best results per input setting.}
    \label{tab:main-results}
    \setlength{\tabcolsep}{1.0pt}
    \renewcommand{\arraystretch}{0.93}
    \begin{tabular*}{0.97\textwidth}{@{\extracolsep{\fill}}lcrrrrrrrrcc@{}}
        \toprule
        & & \multicolumn{4}{c}{Semantic mIoU ($\uparrow$)}
        & \multicolumn{4}{c}{Geometric IoU ($\uparrow$)} & & \\
        \cmidrule(lr){3-6}\cmidrule(lr){7-10}
        Method  & Input
        & 1\,s & 2\,s & 3\,s & Avg.
        & 1\,s & 2\,s & 3\,s & Avg.
        & Params & Venue \\
        \midrule
        $I^2$-World  & Occ GT
        & 47.62 & 38.58 & 32.98 & 39.73 & 54.29 & 49.43 & 45.69 & 49.80 & 22.71M & ICCV 2025 \\
        Occ-LLM  & Occ GT
        & 24.02 & 21.65 & 17.29 & 20.99 & 36.65 & 32.14 & 28.77 & 35.52 & 7B & ICRA 2025 \\
        RenderWorld & Occ GT
        & 28.69 & 18.89 & 14.83 & 20.89 & 37.74 & 28.41 & 24.08 & 30.08 & N/A & ICRA 2025 \\
        OccLLaMA-O  & Occ GT
        & 25.05 & 19.49 & 15.26 & 19.93 & 34.56 & 28.53 & 24.41 & 29.17 & 7B & ICRA 2026 \\
        GenieDrive & Occ GT
        & 50.47 & 41.47 & 35.83 & 42.59 & 56.87 & 51.46 & 47.08 & 51.80 & 3.47M & CVPR 2026 \\
        GAST  & Occ GT
        & \cellcolor[HTML]{ECE6FF}\underline{55.54}
        & \cellcolor[HTML]{ECE6FF}\underline{46.33}
        & \cellcolor[HTML]{ECE6FF}\underline{40.18}
        & \cellcolor[HTML]{ECE6FF}\underline{47.40}
        & 60.77
        & \cellcolor[HTML]{ECE6FF}\underline{55.97}
        & \cellcolor[HTML]{ECE6FF}\underline{51.96}
        & \cellcolor[HTML]{ECE6FF}\underline{56.24} & 12.09M & ECCV 2026 \\
        \textbf{MotionWorld} & Occ GT
        & 54.48 & 43.47 & 37.40 & 45.12
        & \cellcolor[HTML]{ECE6FF}\underline{61.27} & 54.88 & 50.88 & 55.68 & 0 & -- \\
        \textbf{MotionWorld-Refine} & Occ GT
        & \cellcolor[HTML]{D8C7FF}\textbf{57.09}
        & \cellcolor[HTML]{D8C7FF}\textbf{47.40}
        & \cellcolor[HTML]{D8C7FF}\textbf{41.49}
        & \cellcolor[HTML]{D8C7FF}\textbf{48.66}
        & \cellcolor[HTML]{D8C7FF}\textbf{65.86}
        & \cellcolor[HTML]{D8C7FF}\textbf{61.12}
        & \cellcolor[HTML]{D8C7FF}\textbf{57.10}
        & \cellcolor[HTML]{D8C7FF}\textbf{61.38} & 1.58M & -- \\
        \midrule
        $I^2$-World  & Camera
        & 21.67 & 18.78 & 16.47 & 18.97 & 30.55 & 28.76 & 26.99 & 28.77 & 22.71M & ICCV 2025 \\
        Occ-LLM & Camera
        & 11.28 & 10.21 & 9.13 & 10.21 & 27.11 & 24.07 & 20.19 & 23.79 & 7B & ICRA 2025 \\
        RenderWorld  & Camera
        & 2.83 & 2.55 & 2.37 & 2.58 & 14.61 & 13.61 & 12.98 & 13.73 & N/A & ICRA 2025 \\
        OccTENS-F  & Camera
        & 17.17 & 10.38 & 7.82 & 11.79 & 27.60 & 25.14 & 20.33 & 24.35 & N/A & RAL 2026 \\
        OccLLaMA  & Camera
        & 10.34 & 8.66 & 6.98 & 8.66 & 25.81 & 23.19 & 19.97 & 22.99 & 7B & ICRA 2026 \\
        SparseWorld & Camera
        & 14.93 & 13.15 & 11.51 & 13.20 & 22.96 & 22.10 & 21.05 & 22.03 & N/A & AAAI 2026 \\
        SparseWorld-TC-Small  & Camera
        & 16.47 & 15.08 & 13.94 & 15.16 & 22.80 & 22.35 & 21.70 & 22.28 & 79.43M & CVPR 2026 \\
        GAST  & Camera
        & \cellcolor[HTML]{ECE6FF}\underline{22.90}
        & \cellcolor[HTML]{ECE6FF}\underline{19.93}
        & \cellcolor[HTML]{ECE6FF}\underline{17.17}
        & \cellcolor[HTML]{ECE6FF}\underline{20.16}
        & \cellcolor[HTML]{D8C7FF}\textbf{31.62}
        & \cellcolor[HTML]{D8C7FF}\textbf{29.92}
        & \cellcolor[HTML]{D8C7FF}\textbf{28.00}
        & \cellcolor[HTML]{D8C7FF}\textbf{29.87} & 12.09M & ECCV 2026 \\
        \textbf{MotionWorld}  & Camera
        & 22.47 & 19.29 & 17.04 & 19.62 & 29.95 & 27.69 & 25.75 & 27.82 & 0 & -- \\
        \textbf{MotionWorld-Refine}  & Camera
        & \cellcolor[HTML]{D8C7FF}\textbf{22.93}
        & \cellcolor[HTML]{D8C7FF}\textbf{20.26}
        & \cellcolor[HTML]{D8C7FF}\textbf{18.11}
        & \cellcolor[HTML]{D8C7FF}\textbf{20.53}
        & \cellcolor[HTML]{ECE6FF}\underline{31.22}
        & \cellcolor[HTML]{ECE6FF}\underline{29.49}
        & \cellcolor[HTML]{ECE6FF}\underline{27.66}
        & \cellcolor[HTML]{ECE6FF}\underline{29.49} & 1.58M & -- \\
        \bottomrule
    \end{tabular*}
\end{table*}

\begin{table*}[t]
    \centering
    \setlength{\abovecaptionskip}{0pt}
    \caption{Long-horizon occupancy forecasting on Occ3D-nuScenes from 1 to
    8 seconds. Dark and light purple denote the best and second-best result
    at each horizon, respectively.}
    \label{tab:long-horizon}
    \setlength{\tabcolsep}{2pt}
    \renewcommand{\arraystretch}{0.95}
    \begin{tabular*}{0.97\textwidth}{@{\extracolsep{\fill}}lccccccccc@{}}
        \toprule
        & \multicolumn{9}{c}{Semantic mIoU (\%) $\uparrow$} \\
        \cmidrule(lr){2-10}
        Method & 1s & 2s & 3s & 4s & 5s & 6s & 7s & 8s & Avg. \\
        \midrule
        COME~\citep{NeurIPS2026_COME}
        & 33.78 & 24.57 & 21.35 & 18.25 & 15.84 & 13.85 & 12.99 & 11.96 & 19.07 \\
        GAST~\citep{ArXiv2026_GAST}
        & 36.23 & 30.61 & 27.13 & 24.36 & 21.98 & 19.81 & 17.83 & 15.96 & 24.12 \\
        \textbf{MotionWorld}
        & \cellcolor[HTML]{ECE6FF}\underline{54.84}
        & \cellcolor[HTML]{ECE6FF}\underline{43.55}
        & \cellcolor[HTML]{ECE6FF}\underline{37.20}
        & \cellcolor[HTML]{ECE6FF}\underline{32.91}
        & \cellcolor[HTML]{ECE6FF}\underline{29.65}
        & \cellcolor[HTML]{ECE6FF}\underline{26.84}
        & \cellcolor[HTML]{ECE6FF}\underline{24.41}
        & \cellcolor[HTML]{ECE6FF}\underline{22.22}
        & \cellcolor[HTML]{ECE6FF}\underline{33.97} \\
        \textbf{MotionWorld-Refine}
        & \cellcolor[HTML]{D8C7FF}\textbf{57.47}
        & \cellcolor[HTML]{D8C7FF}\textbf{47.53}
        & \cellcolor[HTML]{D8C7FF}\textbf{41.28}
        & \cellcolor[HTML]{D8C7FF}\textbf{36.77}
        & \cellcolor[HTML]{D8C7FF}\textbf{33.09}
        & \cellcolor[HTML]{D8C7FF}\textbf{29.78}
        & \cellcolor[HTML]{D8C7FF}\textbf{26.81}
        & \cellcolor[HTML]{D8C7FF}\textbf{24.00}
        & \cellcolor[HTML]{D8C7FF}\textbf{37.41} \\
        \midrule
        & \multicolumn{9}{c}{Geometric IoU (\%) $\uparrow$} \\
        \cmidrule(lr){2-10}
        Method & 1s & 2s & 3s & 4s & 5s & 6s & 7s & 8s & Avg. \\
        \midrule
        COME~\citep{NeurIPS2026_COME}
        & 44.20 & 36.25 & 32.86 & 30.03 & 26.93 & 24.70 & 23.30 & 21.44 & 29.96 \\
        GAST~\citep{ArXiv2026_GAST}
        & 49.09 & 45.11 & 42.11 & 39.52 & 37.19 & 34.99 & 32.87 & 30.87 & 39.06 \\
        \textbf{MotionWorld}
        & \cellcolor[HTML]{ECE6FF}\underline{61.30}
        & \cellcolor[HTML]{ECE6FF}\underline{54.49}
        & \cellcolor[HTML]{ECE6FF}\underline{50.07}
        & \cellcolor[HTML]{ECE6FF}\underline{46.31}
        & \cellcolor[HTML]{ECE6FF}\underline{42.72}
        & \cellcolor[HTML]{ECE6FF}\underline{39.26}
        & \cellcolor[HTML]{ECE6FF}\underline{35.93}
        & \cellcolor[HTML]{ECE6FF}\underline{32.85}
        & \cellcolor[HTML]{ECE6FF}\underline{45.61} \\
        \textbf{MotionWorld-Refine}
        & \cellcolor[HTML]{D8C7FF}\textbf{65.90}
        & \cellcolor[HTML]{D8C7FF}\textbf{60.81}
        & \cellcolor[HTML]{D8C7FF}\textbf{56.33}
        & \cellcolor[HTML]{D8C7FF}\textbf{52.33}
        & \cellcolor[HTML]{D8C7FF}\textbf{48.37}
        & \cellcolor[HTML]{D8C7FF}\textbf{44.43}
        & \cellcolor[HTML]{D8C7FF}\textbf{40.49}
        & \cellcolor[HTML]{D8C7FF}\textbf{36.59}
        & \cellcolor[HTML]{D8C7FF}\textbf{50.87} \\
        \bottomrule
    \end{tabular*}
\end{table*}

\begin{figure*}[ht]
    \centering
    \includegraphics[width=0.97\linewidth]{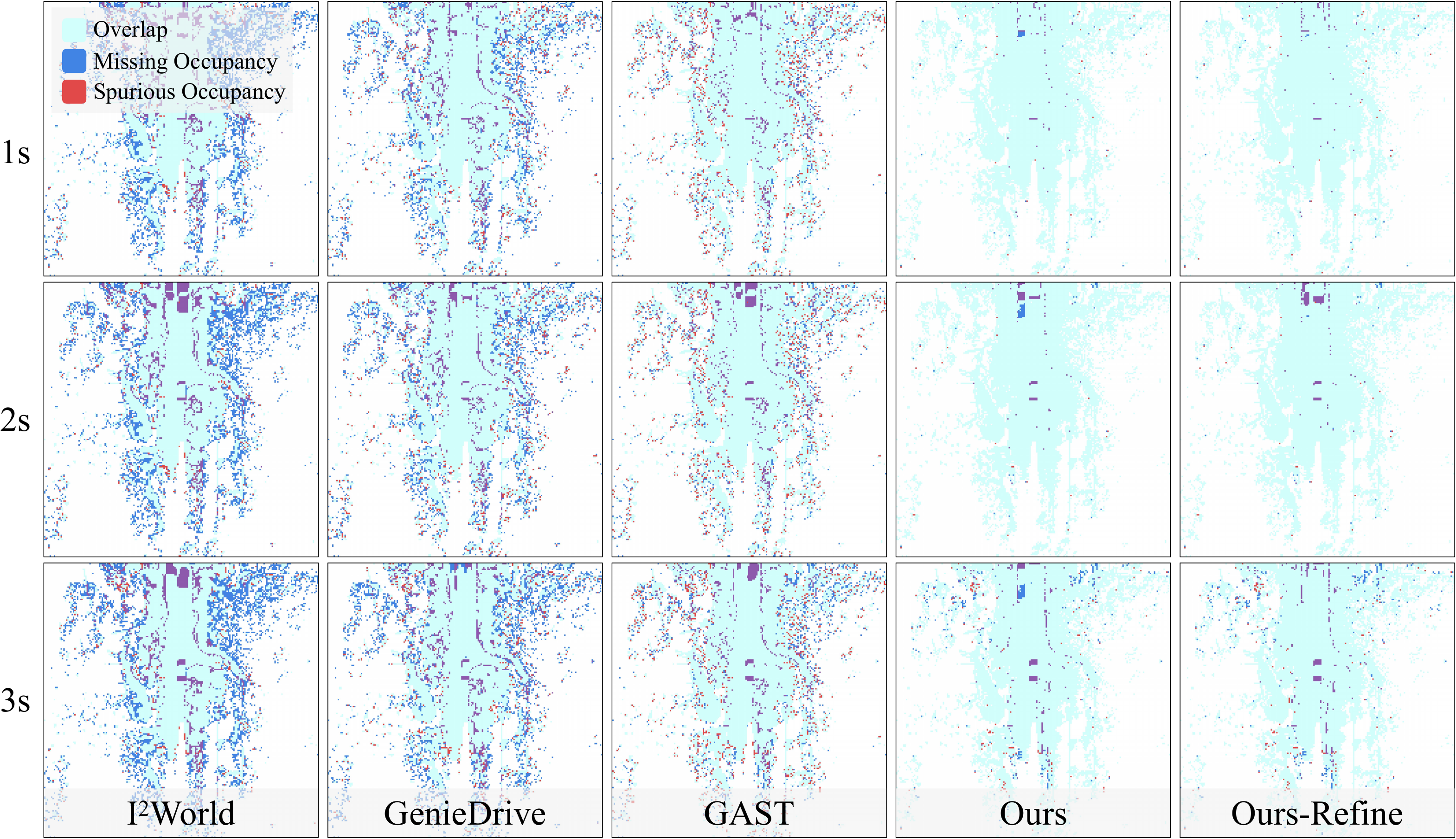}
    \caption{Qualitative occupancy forecasting on Occ3D-nuScenes at 1s/2s/3s. Cyan denotes overlap with the ground truth, whereas
    blue and red indicate missing and spurious occupancy, respectively.}
    \label{fig:ResultVision}
\end{figure*}

\subsection{MotionWorld-Refine}
\label{sec:motionworld-refine}

MotionWorld-Refine leverages MotionWorld's analytical forecast as a structured prior and learns residual corrections for both static occupancy and dynamic instance motion. As illustrated in Fig.~\ref{fig:warp-and-refine}(b), the overall mapping is formulated as
\begin{equation}
\begin{aligned}
&\mathcal{O}_{T+1:T+N_f}^{ref}
=
\operatorname{Refine}\!\Bigl(
\mathcal{O}_{T-N_h+1:T},
\ \mathcal{O}_{T+1:T+N_f},
\\
&\quad \quad \quad\quad\quad\quad\quad\quad\quad
\mathcal{E}^{ego}_{T-N_h+1:T},
\ \mathcal{E}^{ego}_{T:T+N_f}
\Bigr),
\end{aligned}
\end{equation}
where $\mathcal{O}_{T+1:T+N_f}^{ref}$ denotes the refined future occupancy
sequence.

\textit{\textbf{Static residual actions.}}
Historical occupancies are aligned with the future ego frames and compared
with the analytical static forecast. The static branch predicts a voxel-wise
action: \textsc{Keep} the forecast label, \textsc{Erase} an unsupported
voxel, or \textsc{Write} a static class. 
Applying these actions corrects missing, spurious, and mislabeled voxels while preserving static content that requires no modification. 
\textit{\textbf{Dynamic displacement corrections.}}
For each dynamic instance, the refinement branch predicts a bounded planar
position-correction sequence $\delta\mathbf{p}_i^{1:N_f}$ from the aligned
history and analytical forecast. It updates the displacement produced by
SVME as
\begin{equation}
\boldsymbol{\Delta}_i^{\mathrm{ref},\,1:N_f}
=
\boldsymbol{\Delta}_i^{1:N_f}
+
\delta\mathbf{p}_i^{1:N_f}.
\end{equation}
The corrected displacement is applied to the complete current instance using the same rigid extrapolation and future ego warp as SVME, thereby adjusting the predicted trajectory without altering the instance's observed geometry. The refined static and dynamic occupancies are then combined, with dynamic labels taking precedence in voxel conflicts. The training strategy is detailed in Supp. Mat.~\ref{app:training_Strategy}.

\section{Experiments}
\label{sec:experiments}
We evaluate MotionWorld and MotionWorld-Refine against the previous methods~\citep{ArXiv2024_DFITOccworld,ArXiv2024_DOME,ECCV2024_Occworld,ICCV2025_I2World,
ICRA2025_OccLLM,CVPR2026_GenieDrive,ICRA2025_Renderworld,ArXiv2024_Occllama,CVPR2026_SparseWorldTC,RAL2026_OccTENS,ArXiv2026_GAST,AAAI2026_Sparseworld} on Occ3D-nuScenes~\citep{NIPS23_Occ3D}
under both ground-truth and camera-predicted occupancy inputs.
Additional experimental details are provided in
Supp. Mat.~\ref{app:training_Strategy} and Supp. Mat.~\ref{sec:experimental-setup}.

\subsection{Main Results}  
\label{subsec:Quantitative RESULTS}
\textbf{Forecasting accuracy.}
As shown in Table~\ref{tab:main-results}, the parameter-free MotionWorld achieves 44.84 average mIoU and 55.62 average IoU with Occ GT input, remaining competitive with GAST. MotionWorld-Refine further establishes the best results of 48.66 mIoU and 61.38 IoU, outperforming GAST by 1.26 and 5.14 points with only 1.58M parameters. 
Under the Camera setting, MotionWorld-Refine achieves the best average
mIoU of 20.53, while its average IoU of 29.49 remains 0.38 points below
GAST. One possible reason is that our structure-preserving formulation inherits geometric errors from predicted inputs that localized refinement may not
fully recover.

\begin{table}[t]
    \centering
    \caption{Accuracy--efficiency comparison on Occ3D-nuScenes under
    ground-truth occupancy input. MotionWorld is evaluated on CPU.
    FLOPs account only for neural network operations.}
    \vskip -0.1in
    \label{tab:complexity-accuracy}

    \scriptsize
    \setlength{\tabcolsep}{1.5pt}
    \renewcommand{\arraystretch}{0.98}
    \begin{tabular*}{\linewidth}{
        @{\extracolsep{\fill}}lccccc@{}
    }
        \toprule
        Method & \#Params $\downarrow$ & FLOPs $\downarrow$
        & FPS $\uparrow$ & mIoU $\uparrow$ & IoU $\uparrow$ \\
        \midrule
        DOME~\citep{ArXiv2024_DOME}
        & 444.07M & 2928.66G & 6.54 & 27.10 & 36.36 \\
        COME~\citep{NeurIPS2026_COME}
        & 692.97M & 4461.46G & 0.30 & 34.23 & 44.13 \\
        $I^2$-World~\cite{ICCV2025_I2World}
        & 22.67M & 494.58G & 37.04 & 39.73 & 49.80 \\
        GAST~\citep{ArXiv2026_GAST}
        & 12.09M & 416.27G & 74.97 & 47.40 & 56.24 \\
        \midrule
        \textbf{MotionWorld}
        & \textbf{0} & \textbf{0} & \textbf{265.19}
        & 44.84 & 55.62 \\
        \textbf{MotionWorld-Refine}
        & 1.58M & 161.93G & 82.48
        & \textbf{48.66} & \textbf{61.38} \\
        \bottomrule
    \end{tabular*}
\end{table}

\begin{table}[t]
    \centering
    \caption{MotionWorld's core ablations.}
    \label{tab:motionworld-core-ablation}
\vskip -0.1in
    \scriptsize
    \setlength{\tabcolsep}{2pt}
    \renewcommand{\arraystretch}{1.15}
    \begin{tabular*}{\linewidth}{
        @{\extracolsep{\fill}}*{6}{c}@{}
    }
        \toprule
        \makecell[c]{Variant}
        & \makecell[c]{Persistence}
        & \makecell[c]{Whole-scene\\Warp}
        & \makecell[c]{Structured\\Core}
        & \makecell[c]{TIA +\\Fixed CV}
        & \makecell[c]{w/o Backward\\Warp} \\
        \midrule
        mIoU $\uparrow$
        & 12.73 & 41.58 & 41.41 & 44.21 & 44.74 \\
        IoU $\uparrow$
        & 21.89 & 54.98 & 55.00 & 55.48 & 55.56 \\
        \midrule
        \makecell[c]{Variant}
        & \makecell[c]{w/o BCC}
        & \makecell[c]{\textbf{MotionWorld}}
        & \makecell[c]{+ Static\\Refine}
        & \makecell[c]{+ Dynamic\\Refine}
        & \makecell[c]{\textbf{MotionWorld-}\\\textbf{Refine}} \\
        \midrule
        mIoU $\uparrow$
        & 44.60 & 44.84 & 46.96 & 46.15 & \textbf{48.66} \\
        IoU $\uparrow$
        & 55.00 & 55.62 & 61.10 & 55.81 & \textbf{61.38} \\
        \bottomrule
    \end{tabular*}
\end{table}

\begin{table}[t]
    \centering
    \caption{Motion ablation.}
    \label{tab:five_motion_bank_ablation}
\vskip -0.1in
    \scriptsize
    \setlength{\tabcolsep}{1.5pt}
    \renewcommand{\arraystretch}{1.15}
    \begin{tabular*}{\linewidth}{
        @{\extracolsep{\fill}}*{7}{c}@{}
    }
        \toprule
        Motion bank
        & w/o Static & w/o CV & w/o EMA
        & w/o CTR & w/o CA & Ours + VD \\
        \midrule
        $\Delta$ mIoU
        & $-1.9612$ & $+0.0091$ & $-0.2607$
        & $+0.0023$ & $-0.0023$ & $-0.0956$ \\
        $\Delta$ IoU
        & $-0.4503$ & $-0.0018$ & $-0.0262$
        & $-0.0024$ & $-0.0085$ & $-0.0073$ \\
        \bottomrule
    \end{tabular*}
\end{table}

\begin{figure}[t]
    \centering
    \includegraphics[
        width=\linewidth,
        pagebox=cropbox,
        clip
    ]{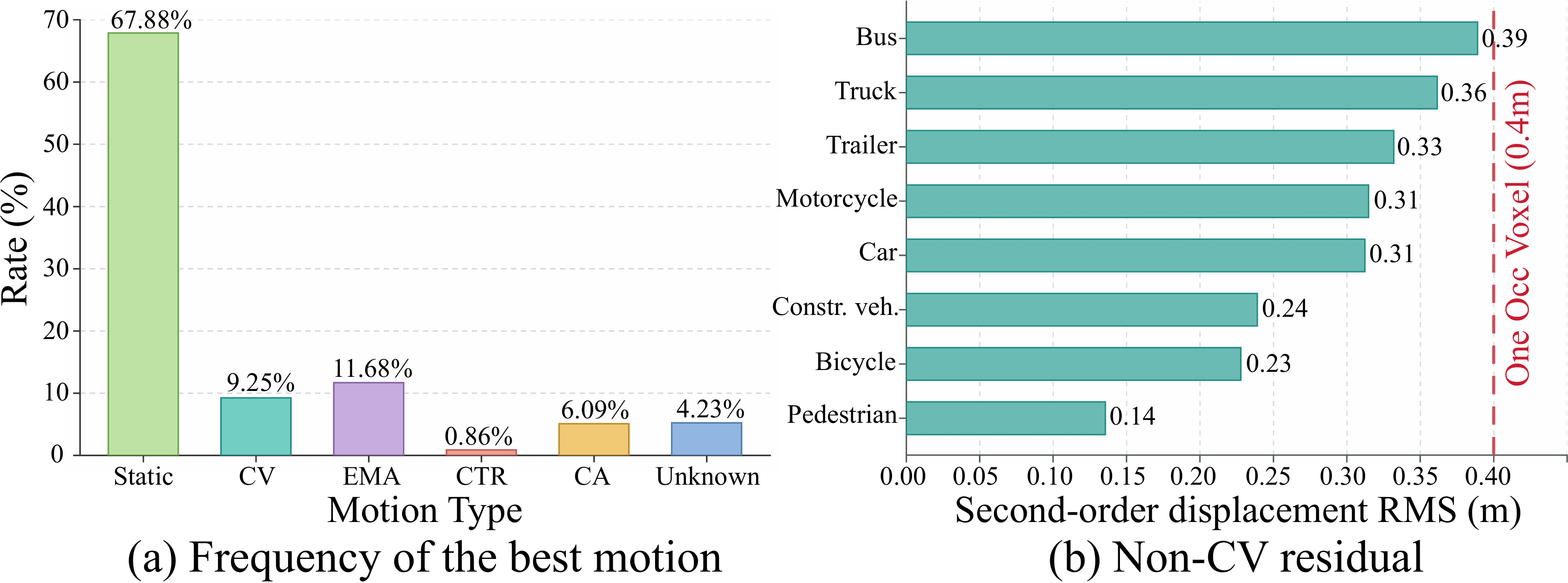}

    \caption{Motion analysis: (a) best-fitting hypotheses,
    (b) non-CV residuals, and (c) longitudinal and lateral accelerations.}
    \label{fig:motion-analysis}
\end{figure}

\textbf{Long-horizon stability.}
We further evaluate long-horizon forecasting up to eight seconds, as reported
in Table~\ref{tab:long-horizon}. Averaged across all forecasting horizons, MotionWorld outperforms
GAST by 9.85 mIoU and 6.55 IoU points, while MotionWorld-Refine raises the
scores to 13.29 and 11.81 points. The persistent advantage at increasing horizons
confirms that propagating static content and complete instances limits the
error accumulation caused by repeated scene generation.

\textbf{Accuracy--efficiency trade-off.}
The complexity--accuracy comparison in
Table~\ref{tab:complexity-accuracy} shows that MotionWorld requires no learned
parameters and reaches 265.19 FPS on two CPU cores, 3.5$\times$ the FPS
reported by GAST. MotionWorld-Refine maintains 82.48 FPS while achieving the
best accuracy. The two variants therefore offer complementary operating
points: maximum efficiency without training, or lightweight refinement for
higher forecasting accuracy.

\textbf{Visual Comparison.} Figure~\ref{fig:ResultVision} visualizes how forecasting errors evolve from
one to three seconds. The baselines exhibit increasingly
dense missing occupancy and scattered false positives, indicating that
generation errors accumulate with the horizon. In contrast, MotionWorld
preserves coherent regions by propagating observed static
content and complete dynamic instances. MotionWorld-Refine retains this
structural continuity while removing residual missing and spurious
voxels.

\subsection{Ablation Studies}
\label{sec:ablations}
\paragraph{Training-free analytical core.}
Table~\ref{tab:motionworld-core-ablation} examines how explicit scene evolution
contributes to MotionWorld. Persistence performs poorly because it ignores both
ego-motion and object motion, whereas whole-scene warping raises mIoU from
12.73 to 41.58 and IoU from 21.89 to 54.98. Separating static and dynamic
content in the structured core preserves this geometric accuracy but, by
itself, does not improve semantic alignment. Associating instances with TIA
and extrapolating them under a fixed constant-velocity model increases mIoU to
44.21. Replacing backward-query warping with forward scattering reduces mIoU
from 44.84 to 44.74, indicating that backward querying better preserves
transformed occupancy under voxel discretization. Removing BCC further lowers
mIoU to 44.60 and IoU to 55.00, confirming its role in recovering static
boundary occupancy. Replacing the shared motion assumption with the
self-validated motion models of SVME ultimately achieves 44.84 mIoU and 55.62
IoU, supporting instance-specific motion selection together with
geometry-preserving warping and completion.

\textbf{Static and dynamic refinement.}
Table~\ref{tab:motionworld-core-ablation} evaluates both refinement
branches on top of MotionWorld. Static refinement improves mIoU
from 44.84 to 46.96 and IoU from 55.62 to 61.10, consistent with the correction of missing and spurious occupancy. Dynamic refinement attains 46.15 mIoU and 55.81 IoU by rectifying instance trajectories while preserving their geometry. Combining both branches yields the best performance, reaching 48.66 mIoU and 61.38 IoU, which supports their complementary roles in correcting the analytical forecast.

\textbf{Motion-bank composition.}
Figure~\ref{fig:motion-analysis}(a) shows that stationary motion
accounts for 67.88\% of the best-fitting hypotheses.
Class-wise non-CV displacement residuals remain below the 0.4\,m
voxel size in Fig.~\ref{fig:motion-analysis}(b), suggesting that
quantization can mask fine-grained departures from constant velocity.
This helps explain why TIA with fixed CV already achieves 44.21 mIoU.
Table~\ref{tab:five_motion_bank_ablation} shows that removing the
stationary candidate or EMA reduces mIoU by 1.9612 or 0.2607,
respectively. Omitting CV, CTR, or CA yields marginal changes,
suggesting overlapping coverage, while adding velocity-decay (VD)
motion slightly reduces both metrics. We retain the five-candidate
bank to cover the observed motion diversity, aiming for robustness
across trajectories despite the small aggregate gains of some candidates.

Additional ablations, limitations, and visualizations are provided
in Supp. Mat.~\ref{sec:Limitation},
\ref{app:additional_ablations}, and \ref{app:additional_visualizations}, respectively.

\section{Conclusion}
We introduce MotionWorld, a training-free analytical framework that casts 4D occupancy forecasting as explicit scene evolution rather than repeated full-scene generation. 
It disentangles static persistence from dynamic instance motion via ego-motion-aware propagation, instance association, and self-validated motion extrapolation, preserving scene structure while reducing long-horizon error accumulation. MotionWorld-Refine learns targeted corrections on top of this structured prior. On Occ3D-nuScenes, MotionWorld achieves competitive accuracy at 265.19 FPS on CPU, while MotionWorld-Refine attains state-of-the-art performance under GT occupancy, highlighting explicit scene evolution as an efficient and interpretable foundation for occupancy world models.

\section{LLM Usage Statement}
OpenAI's ChatGPT was used for language editing 
and grammatical refinement throughout the manuscript. 
All AI-assisted text was reviewed and verified by the 
authors,who take full responsibility for the final content.

{
    \small
    \bibliographystyle{ieeenat_fullname}
    \bibliography{main}
}
\clearpage
\setcounter{page}{1}
\maketitlesupplementary
\section{Additional Experiments}

\subsection{Training Strategy}
\label{app:training_Strategy}

We supervise static residual actions with a class-balanced focal loss, soft
static-IoU loss, and occupancy Dice loss:
\begin{equation}
	\mathcal{L}_{\mathrm{st}}
	=\mathcal{L}_{\mathrm{act}}
	+\lambda_{\mathrm{sIoU}}\mathcal{L}_{\mathrm{sIoU}}
	+\lambda_{\mathrm{occ}}\mathcal{L}_{\mathrm{occ}}.
\end{equation}
Dynamic trajectory corrections are supervised with position, soft
instance-alignment, and confidence-gating losses. The full objective is
\begin{equation}
	\mathcal{L}=\mathcal{L}_{\mathrm{st}}
	+\lambda_{\mathrm{pos}}\mathcal{L}_{\mathrm{pos}}
	+\lambda_{\mathrm{align}}\mathcal{L}_{\mathrm{align}}
	+\lambda_{\mathrm{gate}}\mathcal{L}_{\mathrm{gate}},
	\label{eq:refine-loss}
\end{equation}
where longer forecasting horizons receive larger weights during dynamic
supervision.

\subsection{Experimental Setup}
\label{sec:experimental-setup}

\paragraph{Dataset.}
We conduct experiments on Occ3D-nuScenes~\citep{NIPS23_Occ3D}, a widely used
semantic occupancy benchmark built upon the large-scale nuScenes
dataset~\citep{CVPR2020_nuscenes}. It comprises 600 training scenes and 150 validation scenes, with keyframes sampled at 2\,Hz. 
Each sample covers a spatial range of $[-40,40]\,$m along the $x$- and $y$-axes and $[-1,5.4]\,$m along the
$z$-axis. With an isotropic voxel size of $0.4\,$m, the space is discretized
into a $200\times200\times16$ voxel grid. Each voxel is assigned one of
18 labels, comprising 17 semantic categories and one free-space category.

\paragraph{Evaluation metrics.}
Following prior works~\citep{ECCV2024_Occworld,ICCV2025_I2World,CVPR2026_SparseWorldTC,ArXiv2026_GAST},
we adopt geometric intersection over union (IoU) and semantic mean intersection
over union (mIoU) as the evaluation metrics. Geometric IoU evaluates binary
occupancy by distinguishing occupied voxels from free space, whereas semantic
mIoU measures the class-wise segmentation quality over all non-free semantic
categories. We report both metrics at each future timestamp and their average
over all timestamps on the validation set.

\paragraph{Implementation details.}
Following previous work~\citep{ICCV2025_I2World}, MotionWorld takes five consecutive occupancy frames as input, comprising four historical frames and the current frame, and analytically extrapolates the next six frames. MotionWorld-Refine uses four historical occupancy frames as temporal evidence to refine the six future frames predicted by MotionWorld. Specifically, we employ a lightweight 2D U-Net to predict voxel-wise corrections for static occupancy and an MLP to estimate residual motion corrections for dynamic instances. These refinement modules are trained for 30 epochs using the AdamW optimizer~\citep{Arxiv2017_AdamW} with a weight decay of 0.01. The learning rate is initialized to 0.001 and decayed to zero following a cosine annealing schedule. All experiments are conducted with a total batch size of 8 on eight NVIDIA A100 GPUs.

\begin{figure*}[t]
    \centering
    \includegraphics[width=0.96\linewidth]{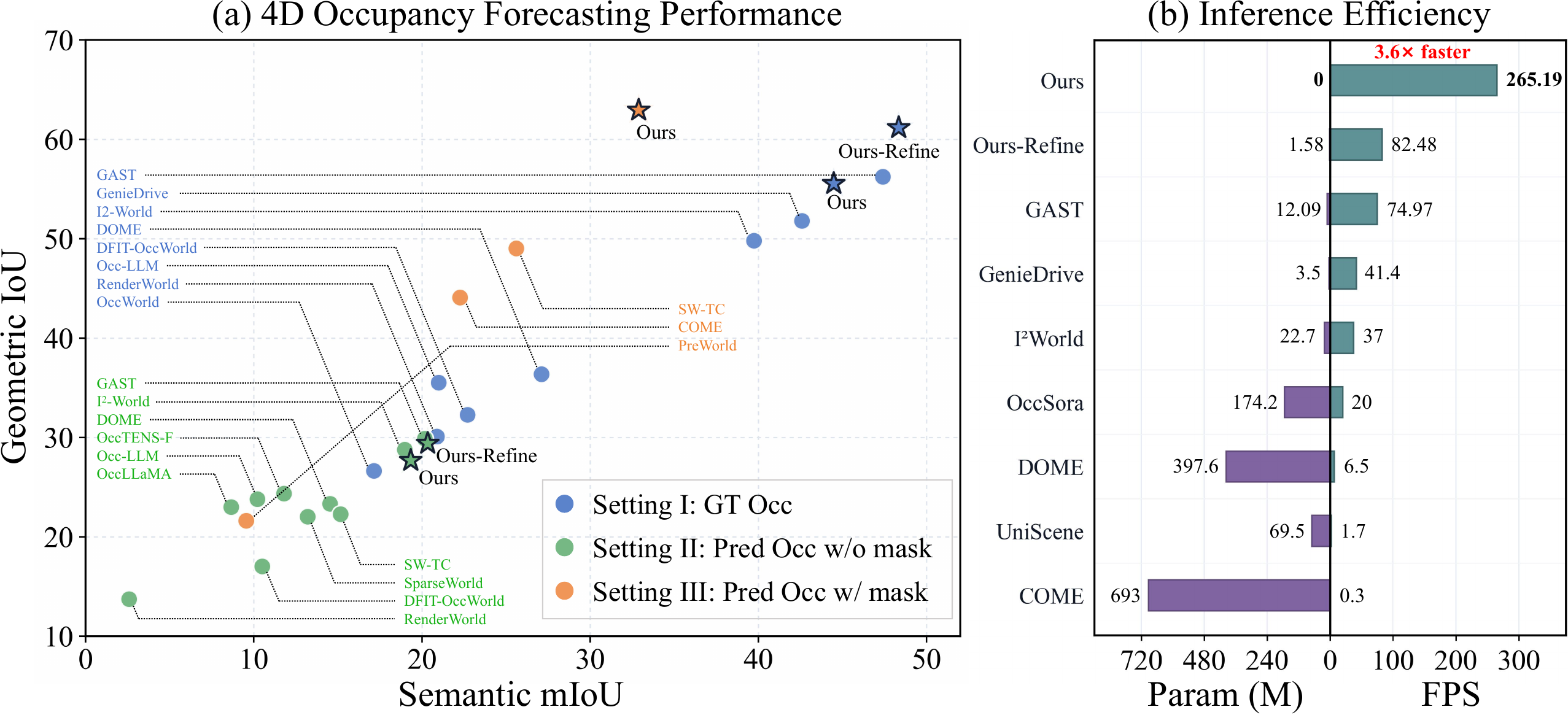} 
    \caption{\textbf{Performance and FPS.} }
    \label{fig:Supp_PerformanceFPS}
\end{figure*}

\begin{figure}[t]
    \centering
    \includegraphics[width=0.97\linewidth]{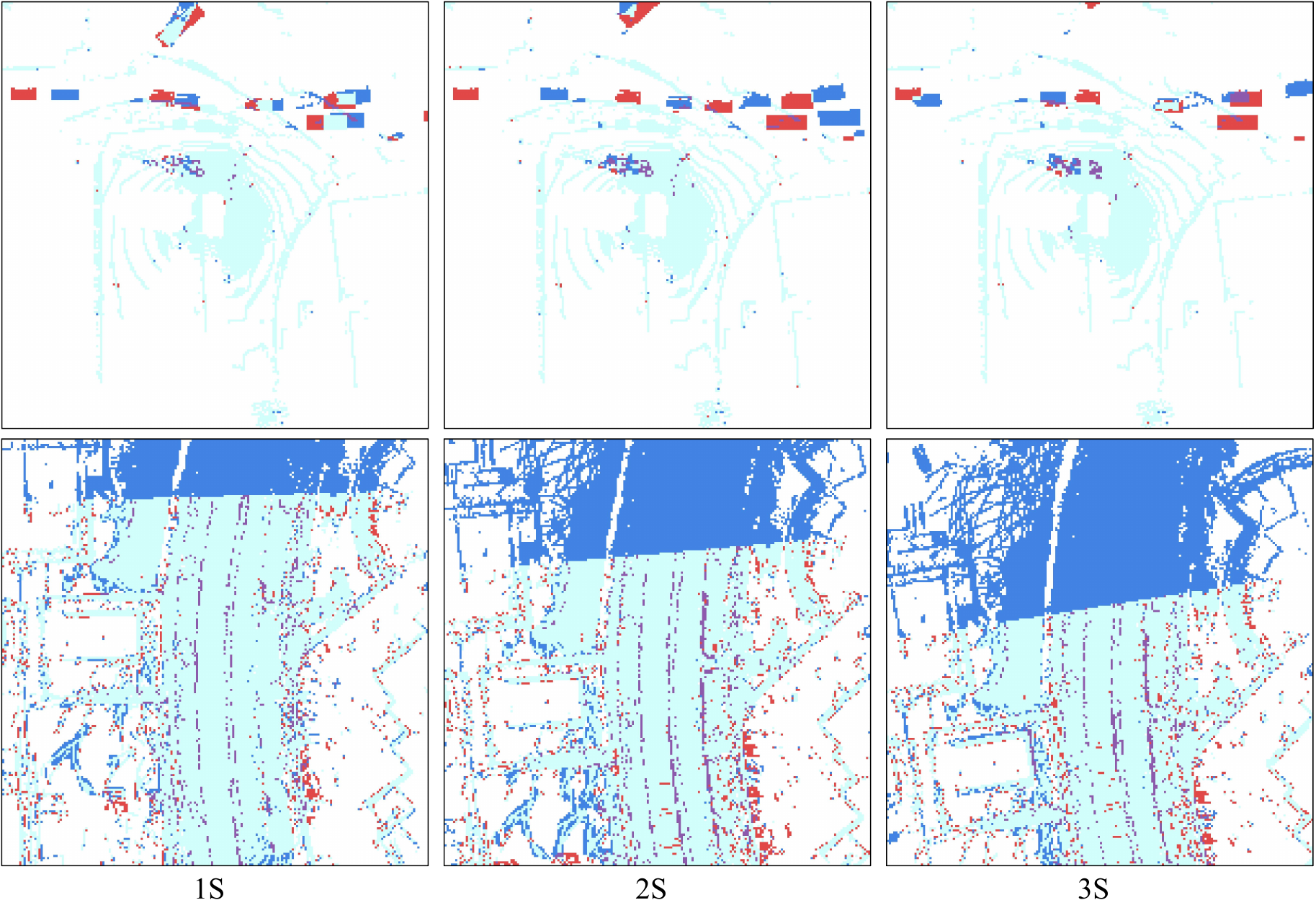} 
\caption{\textbf{Limitations of MotionWorld.} Representative errors in dynamic motion extrapolation (top) and static scene propagation (bottom) over increasing prediction horizons.}
    \label{fig:Supp_Limitation}
\end{figure}

\subsection{Performance and Efficiency}
\label{sec:Performance-Efficiency}
Fig.~\ref{fig:Supp_PerformanceFPS} presents scatter plots comparing the performance and inference efficiency of different methods across various settings. Our method achieves a favorable trade-off between forecasting performance and computational efficiency.

\subsection{Limitations}
\label{sec:Limitation}
Despite its strong structural preservation, MotionWorld remains constrained by
its propagation-based formulation. First, the predefined motion primitives
cannot fully capture nonlinear behaviors such as turning and
interaction-induced motion, resulting in instance-level displacement errors. Second, static propagation can only preserve previously observed scene content as shown in Fig.~\ref{fig:Supp_Limitation}. Regions that are occluded or outside the current field
of view cannot be recovered when they become visible in future ego frames,
leading to large coherent missing regions as the prediction horizon increases.

\section{Additional Ablations}
\label{app:additional_ablations}
\begin{table}[t]
    \centering
    \caption{Ablation of instance association strategies.}
    \label{tab:matching_ablation}
    \footnotesize
    \setlength{\tabcolsep}{3.5pt}
    \renewcommand{\arraystretch}{1.1}
    \begin{tabular}{@{}lccccc@{}}
        \toprule
        Matcher
        & \multicolumn{3}{c}{mIoU at Horizon (\%)}
        & Overall
        & IoU \\
        \cmidrule(lr){2-4}
        & 1\,s
        & 2\,s
        & 3\,s
        & mIoU (\%)
        & (\%) \\
        \midrule
        Nearest Neighbor
        & 54.3074
        & 43.3683
        & 37.3408
        & 44.7369
        & 55.5793 \\
        Greedy One-to-One
        & \textbf{54.4876}
        & \textbf{43.4899}
        & \textbf{37.4095}
        & \textbf{44.8557}
        & 55.6156 \\
        Hungarian (Ours)
        & 54.4801
        & 43.4704
        & 37.3986
        & 44.8427
        & \textbf{55.6163} \\
        \bottomrule
    \end{tabular}
\end{table}

\begin{table}[t]
    \centering
    \caption{Sensitivity to occupancy history length.}
    \label{tab:supp_history_length}
    \footnotesize
    \setlength{\tabcolsep}{0pt}
    \renewcommand{\arraystretch}{1.1}
    \begin{tabular*}{\linewidth}{
        @{\extracolsep{\fill}}ccccc@{}
    }
        \toprule
        \shortstack{Total\\frames}
        & \shortstack{Previous\\frames}
        & mIoU$\uparrow$
        & Dyn. mIoU$\uparrow$
        & IoU$\uparrow$ \\
        \midrule
        3 & 2 & 44.18 & 47.86 & 55.53 \\
        4 & 3 & 44.45 & 48.78 & 55.56 \\
        5 & 4 & 44.66 & 49.38 & 55.59 \\
        6 & 5 & 44.67 & 49.45 & 55.57 \\
        \bottomrule
    \end{tabular*}
\end{table}

\begin{table}[t]
    \centering
    \caption{Generalization of MotionWorld across different
    occupancy inputs on Occ3D-nuScenes.}
    \label{tab:different_occ_inputs}
    \scriptsize
    \setlength{\tabcolsep}{3pt}
    \renewcommand{\arraystretch}{1.1}
    \begin{tabular}{@{}lcccccccc@{}}
        \toprule
        Occupancy Input
        & \multicolumn{4}{c}{mIoU (\%)}
        & \multicolumn{4}{c}{IoU (\%)} \\
        \cmidrule(lr){2-5}
        \cmidrule(lr){6-9}
        & 1\,s & 2\,s & 3\,s & Overall
        & 1\,s & 2\,s & 3\,s & Overall \\
        \midrule
        BEVDet~\citep{Arxiv2021_BevDet}
        & 16.53 & 14.29 & 12.48 & 14.43
        & 25.43 & 23.26 & 21.16 & 23.29 \\
        FBOcc~\citep{Arxiv23_FBOCC}
        & 19.56 & 16.73 & 14.76 & 17.03
        & 26.60 & 24.47 & 22.68 & 24.61 \\
        STCOcc~\citep{CVPR2025_STCOcc}
        & 21.51 & 18.31 & 16.09 & 18.64
        & 29.75 & 27.36 & 25.36 & 27.52 \\
        ALOcc~\citep{ICCV2025_ALOcc}
        & \textbf{22.47}
        & \textbf{19.29}
        & \textbf{17.04}
        & \textbf{19.62}
        & \textbf{29.95}
        & \textbf{27.69}
        & \textbf{25.75}
        & \textbf{27.82} \\
        \bottomrule
    \end{tabular}
\end{table}

\begin{table}[t]
    \centering
    \caption{Sensitivity to the main parameters.
    Bold values are the defaults.}
    \label{tab:supp_parameter_sensitivity}
    \footnotesize
    \setlength{\tabcolsep}{3.2pt}
    \renewcommand{\arraystretch}{1.1}
    \begin{tabular}{@{}lcccc@{}}
        \toprule
        Parameter
        & Tested values
        & \shortstack{mIoU\\range}
        & \shortstack{Dyn. mIoU\\range}
        & \shortstack{IoU\\range} \\
        \midrule
        $d_{\mathrm{max}}$ (m)
        & 10 / \textbf{15} / 20
        & 44.43--44.53
        & 48.69--48.97
        & 55.53--55.57 \\
        $r_{\mathrm{mass}}$
        & 0.30 / \textbf{0.50} / 0.70
        & 44.41--44.56
        & 48.63--49.07
        & 55.54--55.57 \\
        $\tau_{\mathrm{static}}$
        & 0.30 / \textbf{0.40} / 0.50
        & 44.42--44.48
        & 48.66--48.84
        & 55.54--55.55 \\
        $\lambda_{\mathrm{comp}}$
        & 0 / \textbf{0.03} / 0.06
        & 44.47--44.48
        & 48.82--48.83
        & 55.55--55.55 \\
        \bottomrule
    \end{tabular}
\end{table}

\subsection{Matching type selection.}
\label{app:Matching_selection}
Table~\ref{tab:matching_ablation} shows that Greedy~\citep{Algorithmica2017_greedy} and Hungarian matching yield comparable forecasting accuracy,
indicating that most class-wise association cases are relatively
unambiguous. Nevertheless, Greedy provides no measurable efficiency
advantage in our setting because the assignment matrices are typically
small. We therefore adopt Hungarian matching, which returns an
order-independent, globally minimum-cost one-to-one assignment at
essentially the same computational cost.

\subsection{Effect of History Length.}
\label{app:History_Length}
Table~\ref{tab:supp_history_length} evaluates the sensitivity of MotionWorld to the occupancy history length, where the total number of frames includes the current frame. Increasing the history length from three to five frames improves the overall mIoU from 44.18\% to 44.66\% and the dynamic mIoU from 47.86\% to 49.38\%. Extending the history to six frames yields only marginal improvements and slightly decreases IoU. We therefore use five frames in total, including four previous frames and the current frame.

\subsection{Effect of different occupancy inputs.}
\label{app:occupancy_input}
We further apply MotionWorld to occupancy predictions from four different
perception models without retraining. As reported in
Table~\ref{tab:different_occ_inputs}, the same forecasting pipeline remains
effective across all input sources. ALOcc~\citep{ICCV2025_ALOcc} provides the strongest input and
achieves 19.62\% mIoU and 27.82\% IoU, while the consistent results on BEVDet~\citep{Arxiv2021_BevDet},
STCOcc~\citep{CVPR2025_STCOcc}, and FBOcc~\citep{Arxiv23_FBOCC} demonstrate the plug-and-play compatibility of MotionWorld.

\subsection{Sensitivity to Main Parameters.}
Table~\ref{tab:supp_parameter_sensitivity} evaluates the sensitivity of MotionWorld to its main parameters. Performance remains stable across all tested settings: the maximum variations are only 0.15\% in mIoU, 0.44\% in dynamic mIoU, and 0.04\% in IoU. In particular, the completion weight $\lambda_{\mathrm{comp}}$ has a negligible influence within the tested range. These results demonstrate that MotionWorld is robust to parameter variations and does not rely on careful hyperparameter tuning. We use the bold values as the default configuration in all experiments.

\section{Additional Qualitative Results}
\label{app:additional_visualizations}
\begin{figure*}[t]
    \centering
    \includegraphics[width=0.97\linewidth]{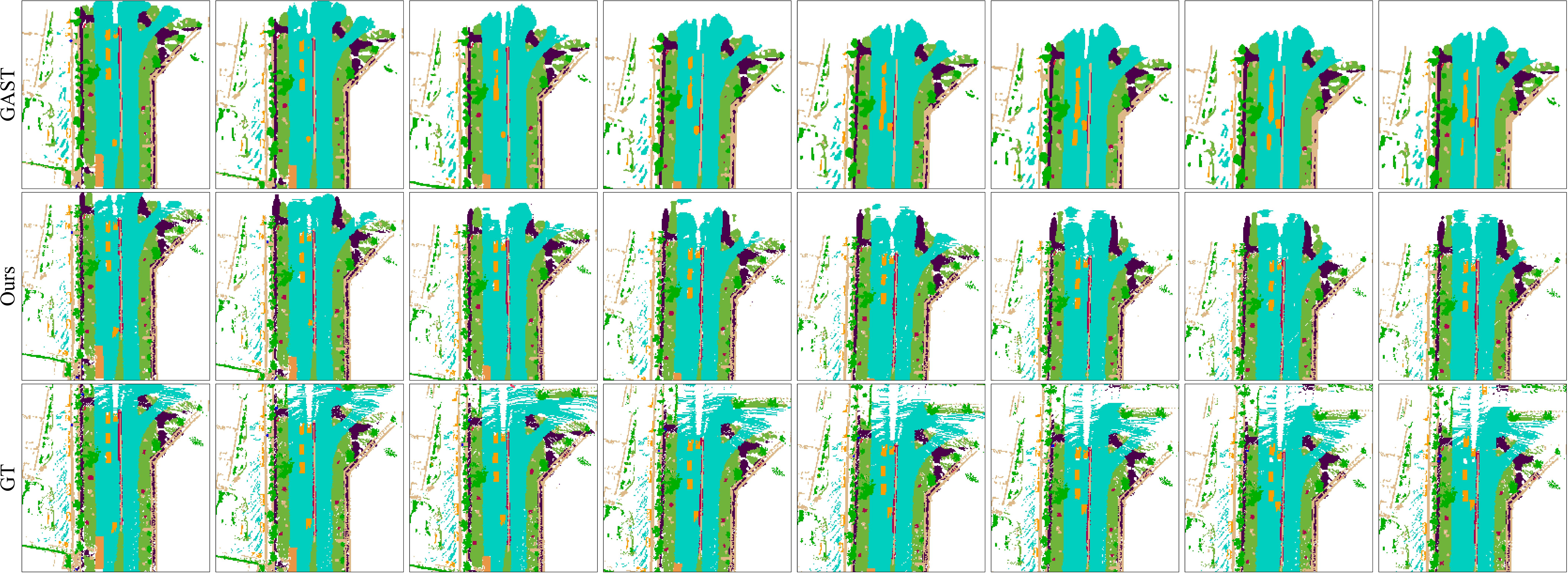} 
    \caption{\textbf{Qualitative results of 8s on Occ3D-nuScenes.} }
    \label{fig:Supp_8svis}
\end{figure*}

\begin{figure*}[t]
    \centering
    \includegraphics[width=0.97\linewidth]{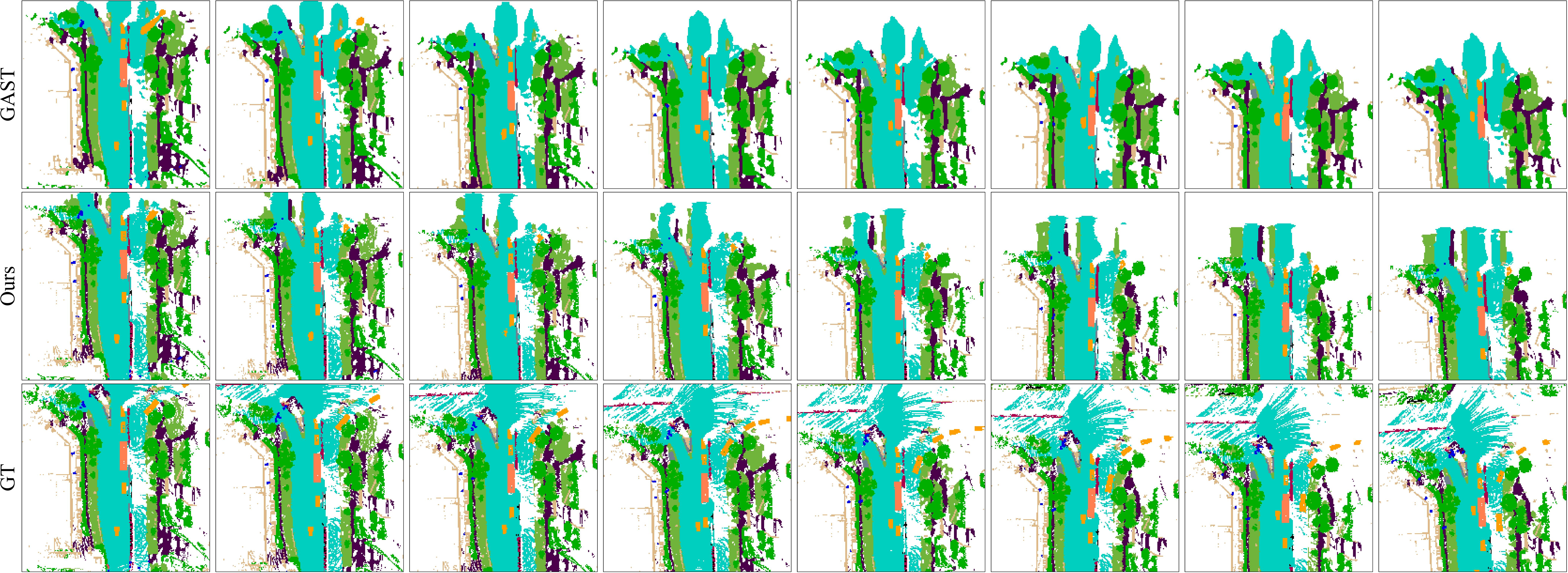} 
    \caption{\textbf{Qualitative results of 8s on Occ3D-nuScenes.} }
    \label{fig:Supp_8svis1}
\end{figure*}

We present additional qualitative results in Fig.~\ref{fig:Supp_Res1}, Fig.~\ref{fig:Supp_Res3}, Fig.~\ref{fig:Supp_8svis} and Fig.~\ref{fig:Supp_8svis1}.

\clearpage
\begingroup
\makeatletter
\setlength{\@fptop}{0pt}
\makeatother
\begin{figure*}[p]
    \centering
    \setlength{\abovecaptionskip}{0pt}
    \begin{adjustbox}{max totalsize={\linewidth}{0.91\textheight}}
    \begin{minipage}{\linewidth}
    \centering
    \includegraphics[width=0.97\linewidth]{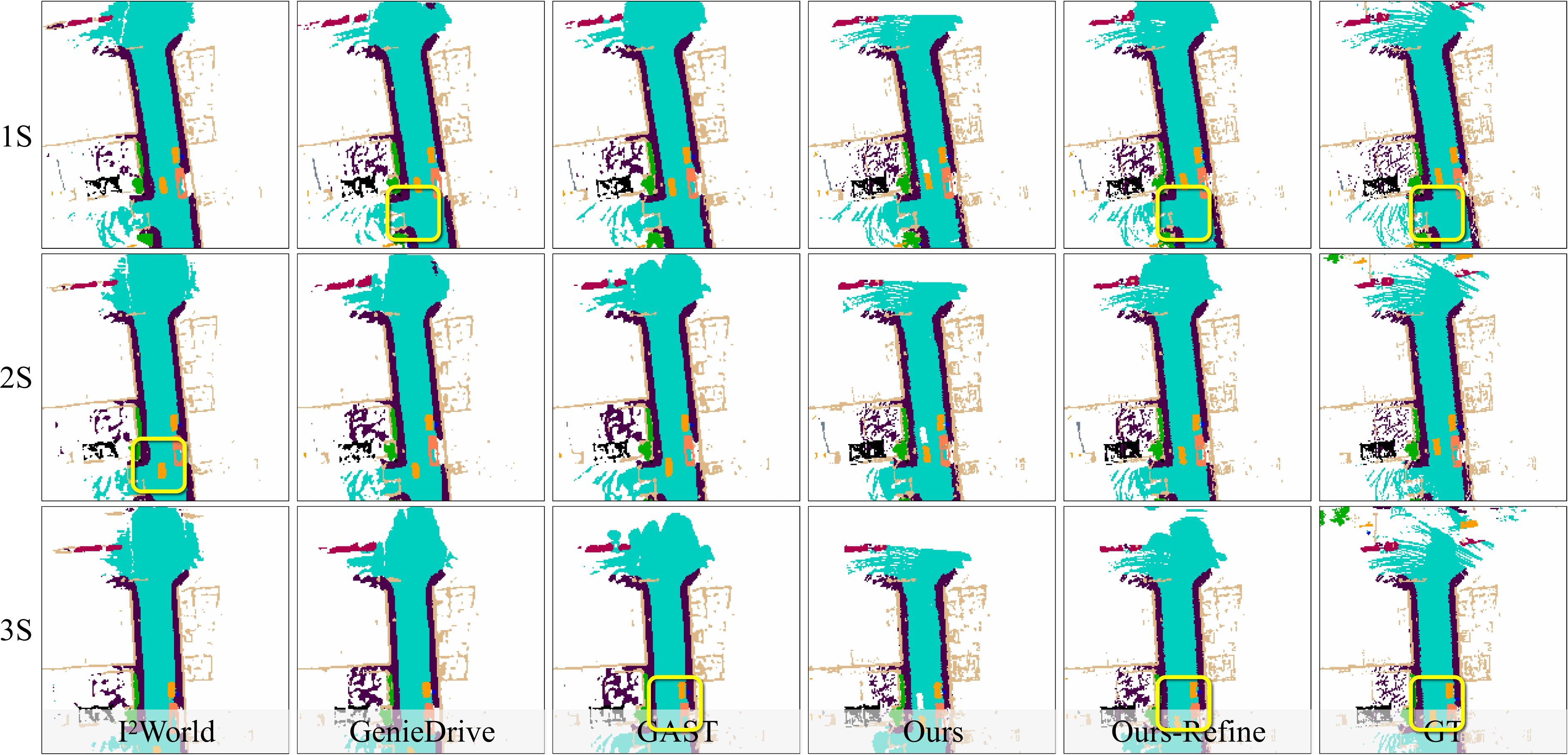}\\
    \includegraphics[width=0.97\linewidth]{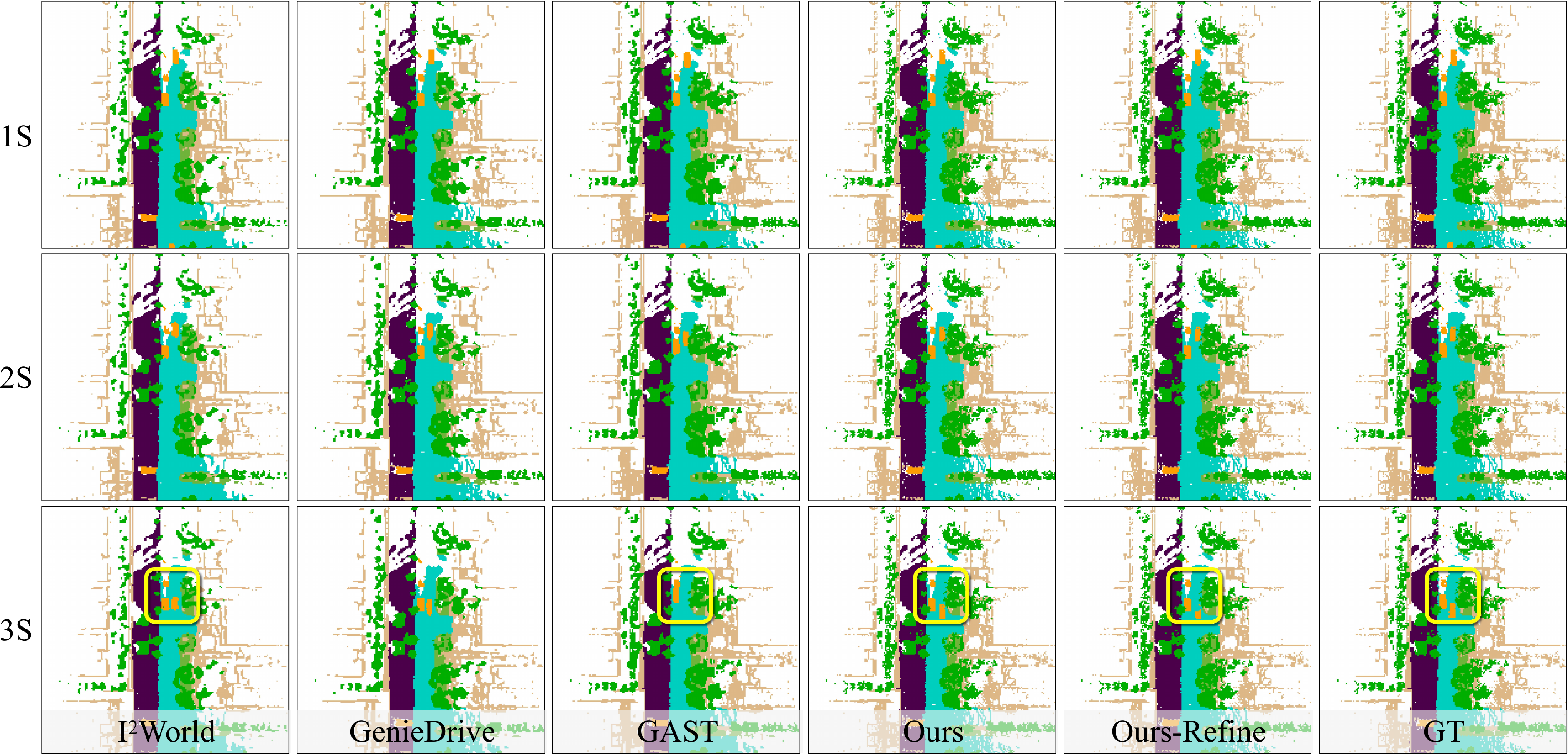}\\
    \includegraphics[width=0.97\linewidth]{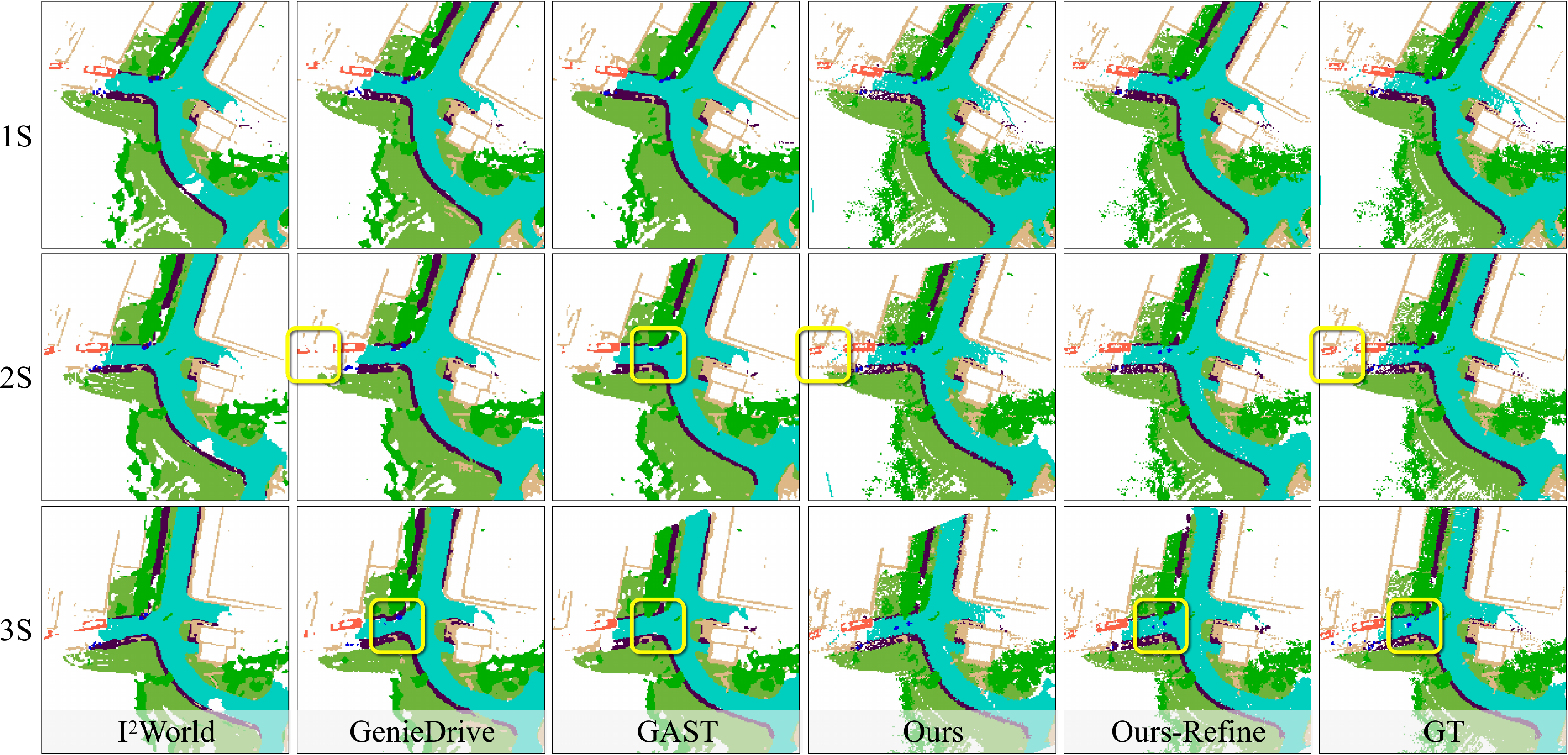}
    \end{minipage}
    \end{adjustbox}
    \caption{\textbf{Qualitative results on Occ3D-nuScenes.} The highlighted boxes show that our method maintains reliable motion estimates.}
    \label{fig:Supp_Res1}
\end{figure*}

\begin{figure*}[p]
    \centering
    \setlength{\abovecaptionskip}{0pt}
    \begin{adjustbox}{max totalsize={\linewidth}{0.91\textheight}}
    \begin{minipage}{\linewidth}
    \centering
    \includegraphics[width=0.97\linewidth]{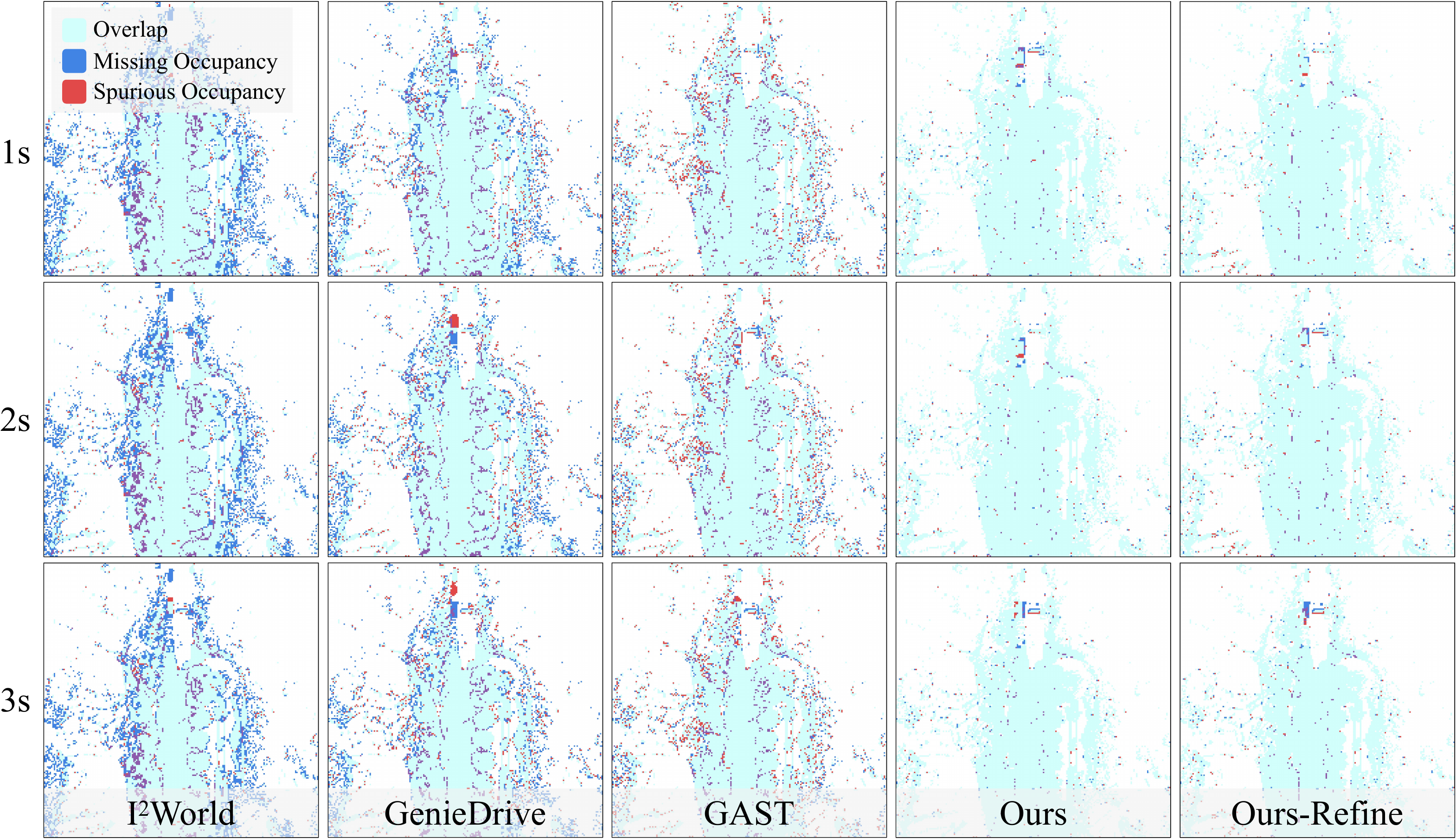}\\
    \includegraphics[width=0.97\linewidth]{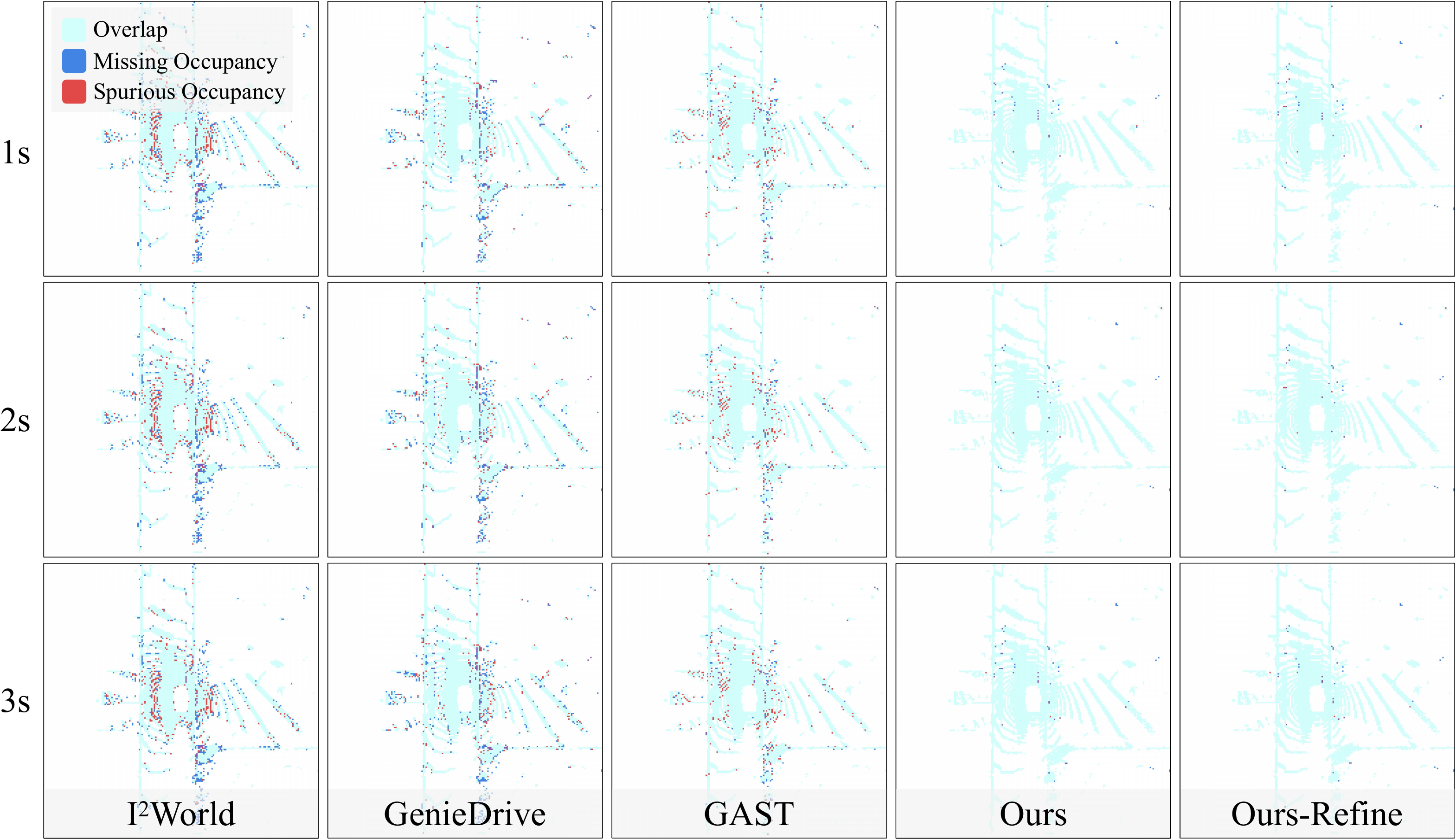}\\
    \includegraphics[width=0.97\linewidth]{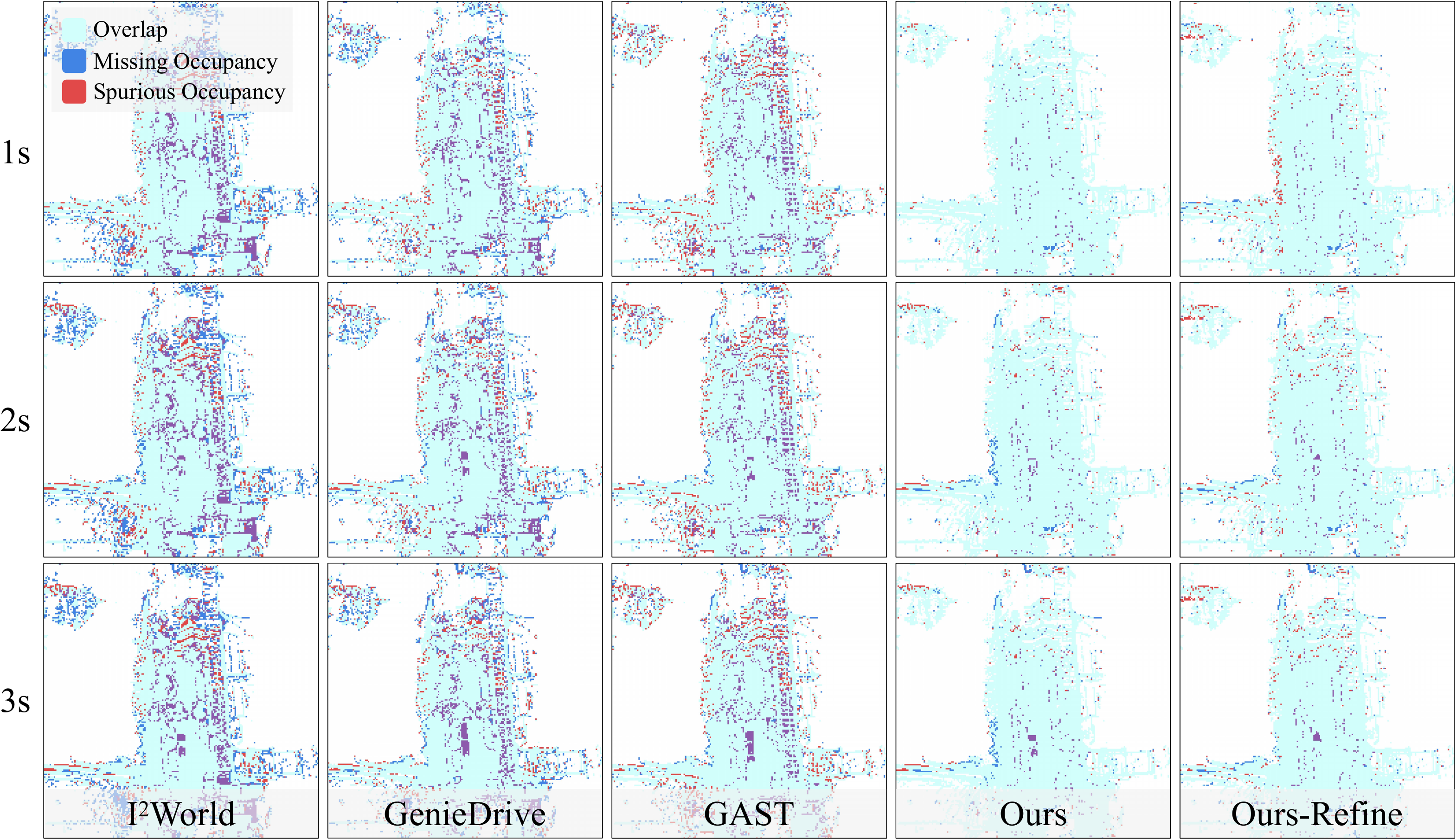}
    \end{minipage}
    \end{adjustbox}
    \caption{\textbf{Qualitative results on Occ3D-nuScenes.} Cyan denotes overlap with the ground truth, whereas blue and red indicate missing and spurious occupancy, respectively.}
    \label{fig:Supp_Res3}
\end{figure*}
\endgroup

\end{document}